\documentclass[lettersize,journal]{IEEEtran}
\usepackage{amsmath,amsfonts}
\usepackage{algorithmic}
\usepackage{algorithm}
\usepackage{array}
\usepackage{textcomp}
\usepackage{stfloats}
\usepackage{url}
\usepackage{verbatim}
\usepackage{graphicx}
\usepackage{cite}
\usepackage{amsmath,amsfonts,bm}

\def\1{\bm{1}}

\def\vk{{\bm{k}}}

\def\vq{{\bm{q}}}

\def\vv{{\bm{v}}}

\def\vx{{\bm{x}}}

\def\mI{{\bm{I}}}
\def\mJ{{\bm{J}}}

\def\mR{{\bm{R}}}

\def\mW{{\bm{W}}}

\DeclareMathAlphabet{\mathsfit}{\encodingdefault}{\sfdefault}{m}{sl}
\SetMathAlphabet{\mathsfit}{bold}{\encodingdefault}{\sfdefault}{bx}{n}

\usepackage{multirow}
\usepackage{colortbl}  
\usepackage{xcolor}    
\usepackage{float}     
\definecolor{customgreen}{rgb}{0.0, 0.5, 0.0} 
\usepackage{makecell} 
\usepackage{comment}
\usepackage{stfloats}

\usepackage{hyperref}
\usepackage{url}
\usepackage[utf8]{inputenc} 
\usepackage[T1]{fontenc}    
\usepackage{url}            
\usepackage{booktabs}       
\usepackage{amsfonts}       
\usepackage{nicefrac}       
\usepackage{microtype}      
\usepackage{xcolor}         
\usepackage{pifont}
\usepackage{graphicx}
\usepackage{amsmath}
\usepackage{amssymb}
\usepackage{adjustbox}
\usepackage{tcolorbox}
\usepackage{xspace}

\tcbuselibrary{skins}
\usepackage{wrapfig}
\usepackage{multirow}
\usepackage{listings}
\usepackage{mathtools}
\usepackage{soul}
\usepackage{xparse}
\usepackage{cuted}
\usepackage{algorithmic}
\usepackage{algorithm}
\definecolor{citecolor}{HTML}{0071bc}
\usepackage{tabularx}  
\usepackage{paralist}
\usepackage[normalem]{ulem}

\definecolor{myred}{HTML}{fdcdac}
\definecolor{mygreen}{HTML}{e6f5c9}
\definecolor{myyellow}{HTML}{fff2ae}

\newcommand{\eg}{\textit{e.g.}\xspace}

\usepackage{diagbox}

\definecolor{pinktoken}{HTML}{EDC6C6}
\definecolor{bluetoken}{HTML}{BDCFD8}

\definecolor{bluelink}{RGB}{0,113,188}
\definecolor{greenlink}{RGB}{0,188,113}
\hypersetup{
    colorlinks=true,%
    citecolor=bluelink,%
    filecolor=red,%
    linkcolor=red,%
}

\usepackage{algorithm}
\usepackage{algorithmic}

\definecolor{mygreen}{RGB}{220,240,230} 

\newcommand{\better}[1]{\cellcolor{mygreen}{#1}}

\newcommand{\gp}[1]{{\footnotesize\color{gray}(#1\%)}}

\begin{document}

\title{Revealing Object Localization Mechanisms via Implicit Coordinates and Scale in LVLMs}

\author{Zhichao Sun, Yidong Ma, Gang Liu, Feilong Chen, Fenglong Xie, Yibo Chen, Xu Tang, Yao Hu, Yongchao Xu$^{*}$
\thanks{\hspace*{0.6em} Zhichao Sun and Yongchao Xu are with School of Computer Science, Wuhan University, China (Email: \{zhichaosun, yongchao.xu\}@whu.edu.cn).}
\thanks{\hspace*{0.6em} Yidong Ma, Gang Liu, Feilong Chen, Fenglong Xie, Yibo Chen, Xu Tang, and Yao Hu are with the Xiaohongshu Inc. (Email: \{mayidong, xiefenglong\}@xiaohongshu.com, \{liugang.spl, phellon.chen, nemochen89, yaoohu\}@gmail.com).}
\thanks{\hspace*{0.6em} $^{*}$Yongchao Xu is the corresponding author.}
\thanks{\hspace*{0.6em} This work has been submitted to the IEEE for possible publication. Copyright may be transferred without notice, after which this version may no longer be accessible.}
}

\markboth{Submitted to IEEE Transactions on Pattern Analysis and Machine Intelligence}%
{Sun \MakeLowercase{\textit{et al.}}: Revealing Object Localization Mechanisms via Implicit Coordinates and Scale in LVLMs}


\maketitle

\begin{abstract}
Understanding object position and image scale is fundamental to
object localization in Large Vision-Language Models (LVLMs).
Yet, how they encode such spatial information is still
not well understood.
In this paper, we uncover two distinct mechanisms underlying these spatial attributes. We show that object position is encoded by a sparse subset of visual tokens. Through theoretical analysis of Rotary Position Embeddings (RoPE), we identify an implicit coordinate system whose real- and imaginary-axis references can be determined in closed form. The corresponding visual tokens, termed Implicit Visual Coordinates (IVC), play a crucial role in localization: removing background tokens substantially degrades grounding accuracy, while reinstating only the 10\% of IVC tokens largely recovers the performance. In contrast, image scale is encoded through the absolute position embeddings (abs-PE) of the vision encoder rather than a specific subset of tokens. Padding the input image systematically contracts predicted bounding boxes. This effect persists even after padding tokens are removed. Remapping the abs-PE of retained tokens to the original unpadded grid restores the correct scale. Based on these findings, we develop IVC-Prune, a training-free, prompt-aware token pruning method that preserves both semantically relevant foreground and IVC tokens. Across five representative LVLMs and twenty benchmarks, IVC-Prune removes 50\% of visual tokens while retaining over 99\% of vanilla performance. 
We further extend the approach to video with IVC-Prune+, which adaptively allocates the token budget across frames and achieves vanilla accuracy using only 10\% of the visual tokens. The source code is available at \url{https://github.com/sunzc-sunny/IVC-Prune-Plus}.

\end{abstract}


\begin{figure*}[t]
    \centering
    \includegraphics[width=\linewidth]{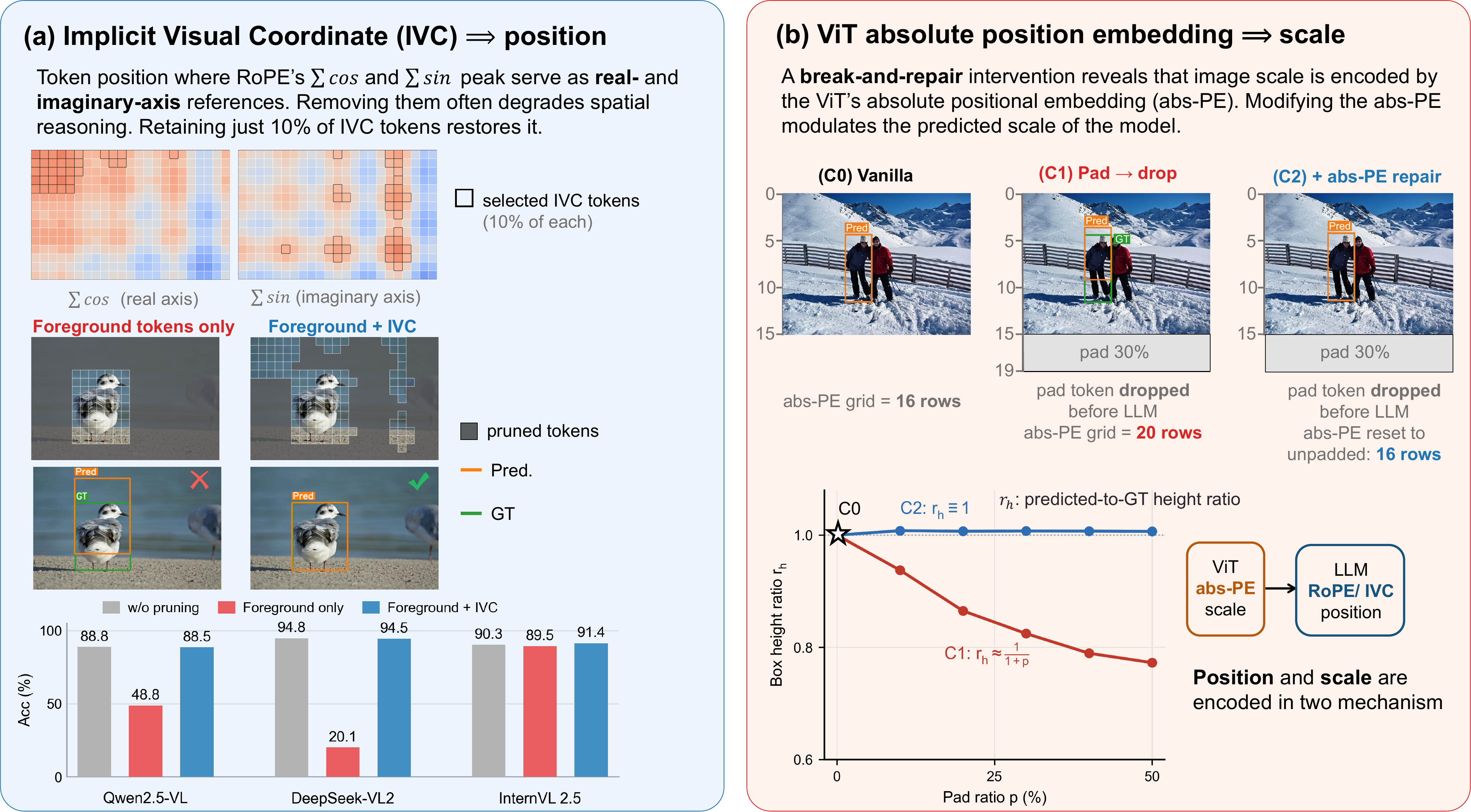}

    \caption{Object localization in LVLMs relies on \emph{two} different mechanisms.
\textbf{(a) Implicit Visual Coordinates (IVC) determine \emph{position}.} Token positions with peak RoPE components ($\sum\cos$, $\sum\sin$) serve as spatial references. Retaining only foreground tokens disrupts visual grounding, whereas reinstating merely 10\% IVC tokens recovers the unpruned performance.
\textbf{(b) ViT absolute positional embedding (abs-PE) determines \emph{scale}.} A break-and-repair intervention: (C0) vanilla input; (C1) bottom-padding the image by ratio $p$ and drop padding tokens before the LLM, yet predictions remain at the \emph{padded} scale ($r_h\!\approx\!\frac{1}{1+p}$); (C2) further repairing retained tokens' abs-PE to match the unpadded grid restores the scale ($r_h\!\approx\!1$).  Together, IVC tokens (LLM RoPE) specify \emph{where} an object is, while abs-PE (ViT) determines the bounding box \emph{scale}. See more details in Sec.~\ref{sec:mechanism}.
}
    \label{fig:intro-figure}

\end{figure*}

\section{Introduction}

\IEEEPARstart{L}arge Vision-Language Models (LVLMs) have demonstrated remarkable capability in casting object localization as a text generation task, autoregressively predicting bounding box coordinates for referring expressions across images of arbitrary resolution. Although this paradigm is foundational to applications such as visual grounding, spatial reasoning, and embodied perception, the internal mechanisms driving this spatial awareness remain poorly understood. Explaining it requires accounting for two distinct spatial factors: \emph{where} an object is located within the image, and \emph{how large} the image is. Notably, the standard LVLM architecture does not explicitly incorporate such spatial priors. These models predominantly rely on Rotary Position Embeddings (RoPE), which strictly encode relative token offsets and therefore lack both an absolute spatial reference frame and awareness of global image extent .

\par
To resolve the mechanism of absolute localization, we first investigate the encoding of \emph{position}. Although RoPE encodes only relative offsets, its
rotation structure admits an implicit absolute reference. Specifically, when a key token's rotation matrix approximates the identity matrix or a $90^\circ$ rotation,  self-attention elegantly isolates the \emph{absolute} positional component of the query. This mathematical property reveals the existence of specialized anchor tokens that serve as spatial references along a \emph{real axis} (identity) and an \emph{imaginary axis} ($90^\circ$ rotation), which can be derived analytically in closed form via the summed cosine and sine components of the embeddings. We term these tokens \textbf{implicit visual coordinates} (IVC). We establish their causal significance in visual grounding (Fig.~\ref{fig:intro-figure}(a)). Restricting the input to only foreground tokens often significantly degrades performance. Reinstating merely 10\% IVC tokens restores accuracy comparable to or even above the unpruned performance.

\par
Beyond position, accurate localization further requires an awareness of the image \emph{scale}, which dictates how a token index translates into a physical image coordinate. We show that this scale information is exclusively provided by the absolute position embeddings (abs-PE) of the vision encoder, a hypothesis validated through a causal break-and-repair intervention (Fig.~\ref{fig:intro-figure}(b)). Specifically, padding an input image causes the predicted bounding boxes to contract in approximate proportion to the padding ratio. Remarkably, this spatial contraction persists even if all padding tokens are discarded before reaching the language decoder. However, reassigning the abs-PE of the surviving tokens to the unpadded coordinate grid successfully recovers the original scale. Consequently, spatial reasoning is governed by two decoupled mechanisms: \emph{position} is anchored by the IVC tokens induced by RoPE, whereas \emph{scale} is strictly regulated by the abs-PE of the vision encoder.

\par
Beyond its theoretical significance, the spatial mechanism has profound implications for model efficiency, particularly in visual token pruning. High-resolution images inherently yield thousands of visual tokens, leading to prohibitive memory usage and long inference latency. To mitigate this, recent studies focus on visual token pruning to remove redundant tokens while maximally preserving performance. Existing approaches can be broadly grouped into two categories: (1) training-based methods that learn to aggregate or select tokens via architectural modifications~\cite{ye2025atp, shao2025growing}; and (2) training-free methods that use attention scores or similarity metrics for token selection~\cite{ye2025fit, arif2025hired,zhang2025vscan,chen2026spider}. While effective for general visual understanding, these methods may suffer substantial performance drops on spatially sensitive tasks such as visual grounding. Our analysis attributes this degradation to the position mechanism specifically. Scale is unaffected by pruning, since the abs-PE is carried by each retained token independently of the selection. Position, in contrast, depends on the presence of the IVC tokens, which are defined by position rather than semantics and are thus overlooked by semantic ranking.

\par
Motivated by these observations, we propose \textbf{IVC-Prune}, a training-free, prompt-aware vision token pruning strategy preserving IVC tokens alongside semantically relevant foreground tokens. IVC tokens are ranked by their summed cosine and sine components from RoPE. For foreground selection that generalizes across architectures, we design a two-stage process. First, we identify semantic seeds using value-vector similarity to mitigate positional bias in raw attention scores. Second, the semantic seeds are aggregated with text tokens to capture all relevant foreground tokens. Furthermore, we extend the framework to the video domain as \textbf{IVC-Prune+}, which decouples the temporal and spatial axes of multimodal RoPE. Here, IVC tokens are selected by first filtering frames along the temporal axis, then locating spatial anchors within retained frames. The foreground budget is likewise allocated per frame rather than globally, yielding balanced query-relevant coverage.

\par

Furthermore, our analysis revises conventional layer-wise token pruning strategies. Prior studies suggest that LVLMs are highly sensitive to token removal in early layers~\cite{Xing_2025_CVPR, ye2025atp}. Our experiments show that this sensitivity stems not from pruning itself, but from inadvertently removing IVC tokens. Provided that IVC tokens are explicitly preserved, model performance remains remarkably robust even when pruning is applied across all layers. Consequently, we compute the retained token set only once at a strategic intermediate layer during prefilling. This selection then prunes the KV caches of all earlier layers and is reused in subsequent ones, maximizing KV-cache reduction for efficient decoding.

\par
We evaluate our proposed approach across five representative LVLMs (Qwen3-VL~\cite{Qwen3-VL}, Qwen2.5-VL~\cite{bai2025qwen2}, InternVL~2.5~\cite{chen2024internvl25}, DeepSeek-VL2~\cite{wu2024deepseek}, and LLaVA-v1.5~\cite{liu2023visual}) on twenty diverse benchmarks, encompassing visual grounding, general reasoning, hallucination evaluation, OCR, and video understanding. Remarkably, IVC-Prune reduces visual tokens by approximately 50\% while maintaining $\geq$99\% of the original performance, and in some cases even improving upon it. In the video domain, IVC-Prune+ approximately matches vanilla accuracy using only 10\% of the tokens across the entire video sequence. Furthermore, IVC tokens can be seamlessly integrated into some prior methods to enhance their performance at an unchanged token budget.

In summary, our main contributions are as follows:

\begin{itemize}
    \item We theoretically demonstrate that LVLMs establish an implicit visual coordinate system through the mathematical structure of RoPE. We reveal that IVC tokens serve as essential anchors for spatial positioning.

    \item We show that the ViT's absolute position embedding causally determines the localization \emph{scale}, established via a break-and-repair intervention. Together with IVC tokens, this reveals a mechanism that explains both where an object is located and at what scale it is represented.

   \item We propose IVC-Prune, a training-free pruning strategy that preserves IVC tokens alongside semantically foreground tokens via a generalizable two-stage selection. Furthermore, the IVC criterion seamlessly enhances existing pruning methods on spatial reasoning tasks.

\end{itemize}
\par
A preliminary version of this work was presented at the Fourteenth International Conference on Learning Representations (ICLR 2026)~\cite{sun2026ivcprune}. This extended manuscript introduces several significant improvements. \textbf{First}, we identify and causally verify a novel positional mechanism absent from the conference version. We demonstrate that the ViT's absolute position embedding determines the \emph{scale} of object localization. To validate this, we conduct break-and-repair interventions and dose-response analyses across diverse padding settings. These findings establish a complete position-scale account, advancing beyond the preliminary version's limited focus on spatial locations. \textbf{Second}, we systematically extend the method from images to videos via IVC-Prune+. This approach decouples the temporal-spatial axes of multimodal RoPE and allocates foreground budgets across frames based on their semantic seeds. While the preliminary version processed video frames independently, IVC-Prune+ formulates image pruning as a single-frame special case of a unified mechanism. This unified approach successfully matches vanilla accuracy using only 10\% of the visual tokens. \textbf{Finally}, we substantially broaden the empirical study. We integrate Qwen3-VL as a fifth backbone and expand the evaluation with additional OCR and long-video benchmarks. Furthermore, we introduce detailed ablations on the frame-level budget allocation of IVC-Prune+, and comprehensively revise the discussion on scope and limitations to reflect our new position-scale findings.

\section{Related Work}

\subsection{Positional Encoding in LVLMs.}
Rotary Position Embedding (RoPE)~\cite{su2024roformer} has emerged as the \textit{de facto} standard for modern LLMs~\cite{yang2025qwen3,xu2026deepseek,zeng2026glm}. To adapt RoPE for LVLMs, many architectures~\cite{liu2023visual,wu2024deepseek,chen2024internvl25} simply flatten visual tokens into a 1D sequence. In contrast, methods like M-RoPE~\cite{wang2024qwen2,huang2026revisiting} decouple the positional dimensions. By allocating distinct RoPE channels to the temporal, height, and width axes, they explicitly preserve the spatiotemporal layout of visual inputs. Furthermore, subsequent works have introduced data-dependent encodings~\cite{yang2026path} for linear attention.

In parallel, most visual encoders used in LVLMs still depend on absolute position embeddings (abs-PE). The foundational ViT~\cite{dosovitskiy2021an} relies on learnable 1D positional embeddings. When adapting higher input resolutions, it resorts to a simple heuristic of 2D bicubic interpolation on the embedding table. This interpolation technique remains standard practice across CLIP-style encoders~\cite{radford2021learning,zhai2023sigmoid} and their subsequent LVLM deployments. Beyond encoder-level interpolation, LVLMs achieve variable-resolution support through system-level strategies, such as dynamic tiling~\cite{chen2024internvl25}, padded tiling~\cite{wu2024deepseek}, or native dynamic-resolution training coupled with M-RoPE~\cite{bai2025qwen2}. Throughout these approaches, adjusting the abs-PE is treated merely as an architectural necessity to process variable-resolution inputs.

Recent studies probe RoPE's internal mechanisms. Xu et al.~\cite{xu2024base} show that the attention advantage of content-relevant keys decays with distance. Others reveal a highly non-uniform, frequency-wise division of labor across distances~\cite{barbero2025round,Jin2025massive,oka2026frequency}: high-frequency components drive distance-specific positional heads, while low-frequency ones act as semantic channels~\cite{barbero2025round}. Departing from these analyses, we show that object localization relies on two complementary mechanisms. First, RoPE establishes an implicit visual coordinate system that serves as an absolute reference for object \emph{position}. Second, the ViT's absolute position embedding provides a global reference that determines localization \emph{scale}.

\subsection{Token Pruning.}
 Modern LVLMs, from open-source families such as Qwen3-VL~\cite{Qwen3-VL}, InternVL3.5~\cite{wang2025internvl3}, and DeepSeek-VL2~\cite{wu2024deepseek} to commercial models~\cite{2025gpt5,Gemini}, increasingly rely on native high-resolution inputs, which yield thousands of visual tokens and make inference cost a major deployment bottleneck. Token pruning mitigates this by reducing tokens in LLMs and LVLMs while preserving performance. In ViTs, methods~\cite{papa2024survey} such as dynamic spatial sparsification~\cite{rao2023dynamic}, token clustering~\cite{zeng2024tcformer}, and joint token-weight pruning~\cite{cao2026madtp++} prune redundant visual tokens for perception and generation tasks. In LLMs, methods such as StreamingLLM~\cite{xiao2024efficient} and MInference~\cite{jiang2024minference} retain attention sink tokens and local context tokens to support long-context. SepLLM~\cite{chen2025sepllm} enhances performance by also preserving separator tokens. In LVLMs, visual tokens typically far outnumber text tokens, making visual token pruning particularly important. 
 
 Existing visual token pruning methods can be broadly classified into \textbf{training-based} and \textbf{training-free} approaches. Training-based approaches generally fall into two subcategories: (1) \emph{Learnable query aggregation}, where models such as Qwen-VL~\cite{bai2024qwenvl}, MQT~\cite{hu2024matryoshka}, LLaMA-VID~\cite{li2024llama}, and VoCo-LLaMA~\cite{ye2025voco} employ learnable queries to aggregate tokens in a manner similar to Q-Former~\cite{li2023blip}; (2) \emph{Learned token selection}, where methods like LVPruning~\cite{sun2025lvpruning} and DynamicLLaVA~\cite{huang2025dynamicllava} train modules to predict which tokens can be safely removed. Through end-to-end training, they effectively learn compact and task-adaptive representations. However, they often require substantial training costs and architectural modifications.

\par
Training-free methods comprise: (1) \emph{Clustering or merging}, such as LLava-PruMerge~\cite{shang2024llava}, SparseVLM~\cite{zhang2024sparsevlm}, PACT~\cite{dhouib2025pact}, and SPIDER~\cite{chen2026spider} which group similar tokens to reduce redundancy and mitigate information loss. However, these methods often require rebuilding token position IDs, which can hurt performance on precise localization tasks such as visual grounding~\cite{chien2025grounding}. (2) \emph{Attention/similarity-based pruning}, including FastV~\cite{chen2024image}, FlowCut~\cite{tong2025flowcut}, TopV~\cite{yang2025topv}, PDrop~\cite{Xing_2025_CVPR}, and SparseVILA~\cite{khaki2025sparsevila}, which use attention scores or similarity metrics to identify important tokens. While effective at preserving prompt-relevant semantic information, these methods often overlook spatially critical tokens, potentially degrading grounding accuracy. Motivated by this gap, we focus on visual grounding as a representative spatially sensitive task. Our theoretical analysis reveals that certain visual tokens implicitly act as spatial coordinates essential for spatial reasoning. Leveraging this insight, we develop a simple but effective pruning strategy that explicitly preserves these visual coordinate tokens alongside semantically relevant ones, yielding superior performance in both visual grounding and general benchmarks.

\section{Localization Mechanisms in LVLMs}
\label{sec:mechanism}

\subsection{Preliminary: Rotary Position Embeddings in Attention}
Rotary Position Embeddings (RoPE)~\cite{su2024roformer} are the \textit{de facto} positional encoding in current LVLMs, injecting positional information through structured rotations of the feature vectors. Given a $d$-dimensional vector $\vv$, RoPE splits it into $d/2$ two-dimensional subspaces. Each pair $(\vv_{2k}, \vv_{2k+1})$, for $k=0,\dots,\frac{d}{2}-1$, is rotated according to its token position $m$:
\begin{equation}
\begin{bmatrix} \vv'_{2k} \\ \vv'_{2k+1} \end{bmatrix} =
\underbrace{
\begin{pmatrix} \cos(m\theta_k) & -\sin(m\theta_k) \\ \sin(m\theta_k) & \cos(m\theta_k) \end{pmatrix}
}_{\triangleq \mR(m, \theta_k)}
\begin{bmatrix} \vv_{2k} \\ \vv_{2k+1} \end{bmatrix},
\label{eq:rope_2d}
\end{equation}
where $\theta_k = 10000^{-2k/d}$ is the fixed frequency of the $k$-th subspace. Let $\mathbf{R}_m = \mathrm{diag}(\mathbf{R}(m, \theta_0), \dots, \mathbf{R}(m, \theta_{d/2-1}))$ denote the block-diagonal matrix that applies these rotations to the full $d$-dimensional vector. Given features $\vx_n$ and $\vx_m$ at absolute positions $n$ and $m$, a self-attention layer forms queries and keys as:
\begin{equation}
\vq_{n} = \mR_{n} (\mW_q \vx_n) \in \mathbb{R}^{d}, \quad \vk_{m} = \mR_{m} (\mW_k \vx_m)\in \mathbb{R}^{d},
\end{equation}
where $\mW_q$ and $\mW_k$ are the query and key projections matrices, respectively. The attention score is their dot product. Since $\mR_{n}$ is orthogonal, $\mR_{n}^\top = \mR_{-n}$, and the score simplifies to:
\begin{align}
\text{AttentionScore}(\vq_{n}, \vk_{m}) &= (\mR_n \mW_q \vx_n)^T (\mR_{m} \mW_k \vx_m) \nonumber \\
&= \vx_n^T \mW_q^T  \mR_{-n} \mR_{m} \mW_k \vx_m \nonumber \\
&= \vx_n^T \mW_q^T \mR_{m-n} \mW_k \vx_m.
\label{eq:relative_attention}
\end{align}
Eq.~\eqref{eq:relative_attention} reveals that the attention score inherently depends on the \emph{relative} position $(m-n)$. This property provides RoPE with a natural mechanism to encode relative positions.

\subsection{Implicit Visual Coordinates: Position Reference}
\label{sec:Coordinate_analysis}

While RoPE naturally encodes relative positions, tasks such as spatial reasoning require knowledge of absolute object positions in an image. This suggests the need for absolute reference coordinates. We hypothesize that models can implicitly establish such coordinates through RoPE's deterministic rotation matrices, whose periodic and orthogonal properties naturally define coordinate reference points. Formally, delving into $\text{AttentionScore}(\vq_{n}, \vk_{m}) = \vx_n^T \mW_q^T  \mR_{-n} \mR_{m} \mW_k \vx_m $ in Eq.~\eqref{eq:relative_attention}, when a key at position $m$ rotates by one of these canonical transformations, the attention it receives is governed solely by $\mR_n$, the query's own absolute positional component. This motivates a direct search: find the specific positions $m$ at which $\mR_m$ realizes these two canonical operators. Such positions would supply an implicit coordinate system against which every other token can be absolutely located.
\par

\medskip
\noindent
\textbf{Real-Axis Reference.}\; We first look for the reference tied to the identity transformation. This means locating positions $m$ at which $\mR_m$ lies closest to the identity matrix $\mI$, measured in squared Frobenius norm:
\begin{align}
\|\mR_{m} - \mI\|_F^2 &= \sum_{k=0}^{d/2-1} \|\mR(m, \theta_k) - \mI_2\|_F^2 \nonumber \\
&= \sum_{k=0}^{d/2-1} \left\| \begin{pmatrix} \cos(m\theta_k)-1 & -\sin(m\theta_k) \\ \sin(m\theta_k) & \cos(m\theta_k)-1 \end{pmatrix} \right\|_F^2 \nonumber \\
&= \sum_{k=0}^{d/2-1} 4\big(1 - \cos(m\theta_k)\big),
\label{eq:frobenius_identity}
\end{align}
where $\mI_2 = \begin{psmallmatrix} 1 & 0 \\ 0 & 1 \end{psmallmatrix}$ and $\mI = \text{diag}(\mI_2, \dots, \mI_2)$. This Frobenius distance shrinks as $\sum_k \cos(m\theta_k)$ grows. Thus, minimizing the distance is the same as maximizing this cosine sum. We take the sum itself as the real-axis score for position $m$:
\begin{equation}
V(m) = \sum_{k=0}^{d/2-1} \cos(m\theta_k),
\label{eq:V_m}
\end{equation}
the total of the \textbf{cosine components} of the rotary embedding over all $d/2$ subspaces. Positions $m$ where $V(m)$ peaks have rotation matrices closest to the identity. These are the natural candidates for real-axis references.

\medskip
\noindent
\textbf{Imaginary-Axis Reference.}\; A coordinate frame needs a second, orthogonal axis. Within each 2D subspace, the $90^\circ$ counterclockwise rotation $\mJ_2 = \begin{psmallmatrix} 0 & -1 \\ 1 & 0 \end{psmallmatrix}$ plays this role. Its block-diagonal extension $\mJ = \mathrm{diag}(\mJ_2, \dots, \mJ_2)$ gives the full-dimensional target. Mirroring the real-axis derivation, we measure how closely $\mR_m$ approaches $\mJ$:
\begin{align}
\|\mR_m - \mJ\|_F^2 &= \sum_{k=0}^{d/2-1} \|\mR(m, \theta_k) - \mJ_2\|_F^2 \nonumber \\
&= \sum_{k=0}^{d/2-1} 4\big(1 - \sin(m\theta_k)\big).
\label{eq:frobenius_j}
\end{align}
This distance is minimized when the sum of sines is maximized. We define this sum as the imaginary-axis score:
\begin{equation}
U(m) = \sum_{k=0}^{d/2-1} \sin(m\theta_k),
\label{eq:U_m}
\end{equation}
the aggregate of the \textbf{sine components} across all subspaces. Positions $m$ where $U(m)$ peaks are natural imaginary-axis candidates. By construction, their rotation sits $90^\circ$ from the real-axis references.

\medskip
\noindent
\textbf{Implications.}\; Together, $V(m)$ in Eq.~\eqref{eq:V_m} and $U(m)$ in Eq.~\eqref{eq:U_m} show that RoPE's mathematical properties naturally enable LVLMs to construct implicit coordinate systems. The two scores pick out the token positions whose rotation matrices realize the identity and $90^\circ$-rotation operators. These positions then serve as fixed anchors for absolute spatial reasoning. We term the corresponding tokens \textbf{implicit visual coordinates} (IVC). This construction follows purely from the closed-form structure of RoPE, not from any learned or task-specific component. It therefore offers a general, architecture-level account of how LVLMs can recover the absolute location of objects in images of arbitrary resolution.

\medskip
\noindent
\textbf{Causal Evidence.}\; As shown in Fig.~\ref{fig:intro-figure}(a), restoring only 10\% of these IVC tokens helps to recover grounding accuracy that is otherwise lost when only semantically relevant tokens are retained, confirming that these positions causally determine \emph{where} an object is reported to be.

\begin{table*}[t]
  \centering
  \small
  \caption{Performance comparison on visual grounding benchmarks across different LVLMs under various input settings. ``Rel. Avg.'' represents the average performance relative to the Vanilla performance.}
\begin{tabular}{@{}ll|cccccccc|r}
    \toprule
    \multirow{2}{*}{\textbf{Model}} & \multirow{2}{*}{\textbf{Input Tokens}} &  
    \multicolumn{3}{c}{\textbf{RefCOCO}} & 
    \multicolumn{3}{c}{\textbf{RefCOCO+}} & 
    \multicolumn{2}{c|}{\textbf{RefCOCOg}} & \multicolumn{1}{c}{\multirow{2}{*}{\textbf{Rel. Avg.}}}
    \\
    &  & testA & testB  & val  & testA  & testB & val  & test & val & \\
    \midrule

    \multirow{3}{*}{\makecell{\textbf{Qwen3-VL} \\ \textbf{8B}}} 
    & Vanilla &  93.3 &  88.0 &  \textbf{91.1} &  90.5 &  80.7 & 86.4 &  88.6 & 88.0 & 100.0\% \\
    &  Foreground tokens   &  56.8  & 52.1 & 53.6 & 55.0 & 48.9 & 51.2 & 50.6 & 51.8 & 59.4\% \\
    & Foreground + 10\% IVC tokens  & \textbf{93.6} & \textbf{88.5}  & 90.8  & \textbf{91.5} & \textbf{83.5} & \textbf{87.9}& \textbf{89.5} & \textbf{88.6} & \textbf{101.1\%} \\
    \midrule

    \multirow{3}{*}{\makecell{\textbf{Qwen2.5-VL} \\ \textbf{7B}}} 
    &  Vanilla &  92.2 &  \textbf{84.7} &  89.6 &  88.0 &  74.3 &  82.8 &  \textbf{86.9} &  86.8 & 100.0\% \\
    &  Foreground tokens   & 58.0 & 39.4 & 49.0 & 56.8 & 39.4 & 48.6 & 44.6 & 44.9 & 55.4\% \\
    & Foreground + 10\% IVC tokens  & \textbf{92.8} & 82.9  & \textbf{89.8}  & \textbf{89.9} & \textbf{77.2} & \textbf{86.2} & 86.0 & \textbf{87.1} & \textbf{101.0\%} \\
 \midrule

    \multirow{3}{*}{\makecell{\textbf{InternVL 2.5} \\ \textbf{8B}}} 
    & Vanilla &  \textbf{94.7} &  86.0 &  90.3 &  91.5 &  78.7 &   85.1 &  87.6 &  87.1 & 100.0\% \\
    & Foreground tokens   & 92.4 & 86.9 & 89.2 & 91.3 & 84.9 & 88.3 & 88.5 & 87.6 & 101.3\% \\
    
    & Foreground + 10\% IVC tokens  & 93.8 & \textbf{89.3} & \textbf{91.1} & \textbf{92.8} & \textbf{85.8} & \textbf{89.5} & \textbf{90.8} & \textbf{89.6} & \textbf{103.2\%} \\

\midrule

    \multirow{3}{*}{\makecell{\textbf{DeepSeek-VL2} \\ \textbf{Small-16B}}} 
    & Vanilla &  \textbf{96.5} &  92.6 &  \textbf{95.2} &  94.7 &  87.9 &  91.4 &  93.3 &  93.2 & 100.0\% \\
    & Foreground tokens  & 21.6 & 18.4 & 20.2 & 19.6 & 17.3 & 18.8 & 17.4 & 17.2 & 20.2\% \\
    & Foreground + 10\% IVC tokens  & 96.0 & \textbf{92.9} & 94.7 & \textbf{94.9} & \textbf{88.5} & \textbf{91.6} & \textbf{93.8} & \textbf{93.8} & \textbf{100.2\%} \\

    \bottomrule
  \end{tabular}
  \label{tab:detailed_only_foreground}
\end{table*}

Tab.~\ref{tab:detailed_only_foreground} presents detailed results of visual grounding performance across multiple LVLMs and input configurations, extending the summary in Fig.~\ref{fig:intro-figure}. For most models (Qwen3-VL~\cite{Qwen3-VL}, Qwen2.5-VL~\cite{bai2025qwen2} and DeepSeek-VL2~\cite{wu2024deepseek}), restricting the inputs to only foreground tokens leads to a substantial performance drop across all benchmarks. Remarkably, augmenting these foreground tokens with just 10\% IVC tokens not only recovers performance but can even surpass the unpruned vanilla performance. This suggests that IVC tokens provide effective visual coordinates required for accurate object localization. An exception arises with InternVL 2.5~\cite{chen2024internvl25}, where the foreground-only setting retains comparatively high accuracy. We hypothesize that this robustness stems from its distinctive image processing strategy, which uses fixed-size thumbnails and tiled images with pre-defined aspect ratios. This fixed-size input may implicitly encode positional and boundary information, reducing the model's reliance on implicit visual coordinates. In contrast, the other LVLMs operate on variable-resolution inputs and thus appear more sensitive to the absence of IVC tokens. Nevertheless, even for InternVL 2.5, adding IVC tokens yields 1.9\% gains. This further confirms the value of IVC tokens.

\subsection{Absolute Position Embedding: Scale Reference}
\label{sec:abspe_scale}

While RoPE enables LVLMs to recover an object's \emph{positions} within the image, visual grounding also requires the global \emph{scale} of the image. We hypothesize that this scale information is provided by the \emph{absolute position embedding} (abs-PE) of the Vision Transformer (ViT). Unlike RoPE's fixed formula, modern LVLMs (such as Qwen3-VL, which build on the SigLIP2~\cite{tschannen2025siglip} vision encoder) handle dynamic resolutions by \emph{bilinearly interpolating} a learned base abs-PE to the specific grid size induced by the input. We argue that the resulting interpolated abs-PE inherently carries structural cues about the grid dimensions, essentially acting as the global scale reference for the Large Language Model (LLM) decoder.

\medskip
\noindent
\textbf{Break-and-Repair Protocol.}\; To causally verify this hypothesis, we design a break-and-repair intervention with three controlled conditions, illustrated in Fig.~\ref{fig:intro-figure}(b):
\begin{itemize}
    \item \textbf{(C0) Vanilla.} The original image is passed through the ViT and LLM unmodified, serving as the reference scale.
    \item \textbf{(C1) Pad-then-drop.} The image is padded by a ratio $p$ before the ViT. Then, the resulting padding tokens are discarded before reaching the LLM. To isolate RoPE effects, LLM token position indexes are reassigned.
    \item \textbf{(C2) Pad-then-drop with abs-PE repair.} Identical to C1, but we manually reset the abs-PE of each retained token back to its original coordinate in the unpadded grid.
\end{itemize}

\begin{figure*}[t]
    \centering
    \includegraphics[width=0.97\linewidth]{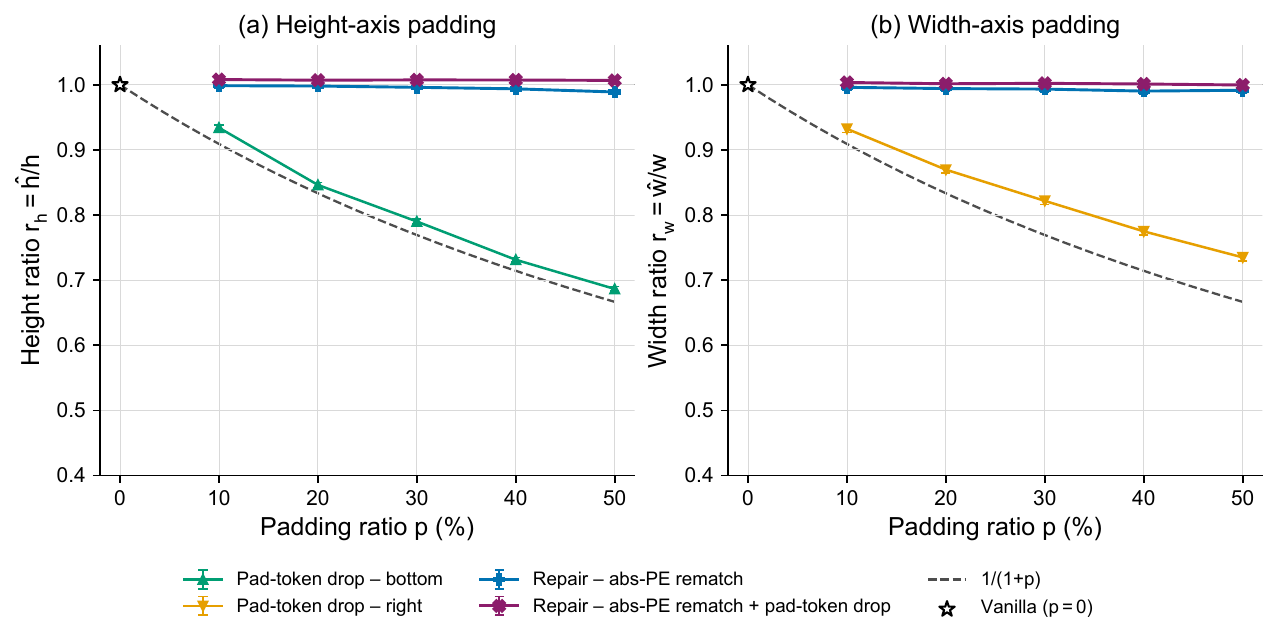}
    \caption{Predicted-scale ratio vs.\ padding ratio $p$ on RefCOCO\textsubscript{testA}: height ($r_h=\hat{h}/h$, bottom padding) and width ($r_w=\hat{w}/w$, right padding). Both follow the theoretical dilution prediction $r=1/(1+p)$ (gray dashed) closely. See more details in Sec.~\ref{sec:abspe_scale}.}
    \label{fig:dose_response}
\end{figure*}

\medskip
\noindent
\textbf{Quantitative Results.}\; We investigate this effect on RefCOCO\textsubscript{testA} with Qwen3-VL 8B by analyzing the predicted-scale ratio in Fig.~\ref{fig:dose_response}. Specifically, we calculate the height ratio $r_h = \hat{h}/h$ for bottom padding. Similarly, we compute the width ratio $r_w = \hat{w}/w$ for right padding. Here $(h, w)$ and $(\hat{h}, \hat{w})$ denote the ground-truth and predicted box sizes, respectively. All predictions are denormalized to the original image scale.
We vary the padding ratio $p \in \{10, 20, 30, 40, 50\}\%$ on both spatial axes. Our evaluation includes the \textbf{C0 Vanilla} baseline with $p=0$. We then test \textbf{C1 pad-token drop} and \textbf{C2 Repair - Abs-PE rematch + pad-token drop}. To strictly rule out the influence of token count, we introduce an additional ablation condition termed \textbf{Repair (Abs-PE rematch)}. In this setting, padding tokens are passed to the LLM without being dropped, and the absolute position encodings (abs-PE) of the original tokens are rematched.

Importantly, both repair conditions maintain a stable ratio of $r \approx 1.0$ across all padding ratios. This stability persists regardless of whether the padding tokens are dropped. The \textbf{Repair (Abs-PE rematch)} condition restores $r \approx 1.0$ while keeping padding tokens in the LLM input, matching the exact token count of C1. Therefore, the scale bias is unlikely to be driven by the sheer number of tokens.

\subsection{Summary of Position and Scale Reference in LVLMs}
The two mechanisms exhibit different roles in object localization. IVC tokens (Sec.~\ref{sec:Coordinate_analysis}) encode the explicit position of an object within the vision token sequence, whereas the ViT abs-PE (Sec.~\ref{sec:abspe_scale}) captures the global spatial scale of the corresponding image. Although our empirical analysis leverages visual grounding as the most direct experimental testbed, this mechanism may generalize to position-sensitive tasks beyond explicit object localization.

\medskip
\noindent
\textbf{Scope of the Claims.}\; Because the role of IVC tokens is derived from the closed-form formulation of RoPE, we expect this property to extend naturally to other LVLMs employing RoPE. Conversely, for scale analysis, our investigation explicitly focuses on architectures that process inputs at \emph{native image resolution} and utilize abs-PE within the ViT.

\section{Method}
\label{sec:method}

\subsection{IVC-Prune: Implicit Visual Coordinate for Token Pruning}

We propose a \emph{training-free} token pruning strategy for LVLMs, applied within the language decoder to enable \emph{prompt-aware} pruning. Motivated by the position-scale decomposition established in Sec.~\ref{sec:mechanism}, our method specifically preserves two crucial visual token types:

\begin{itemize}
    \item \textbf{Implicit Visual Coordinate (IVC) tokens}: tokens that are essential for spatial reasoning.
    \item \textbf{Foreground tokens}: visual tokens that match the text prompt semantically.
\end{itemize}

\medskip
\noindent
\textbf{IVC Token Selection.}\; Sec.~\ref{sec:Coordinate_analysis} gives each token position $m$ two coordinate scores, $V(m)$ in Eq.~\eqref{eq:V_m} and $U(m)$ in Eq.~\eqref{eq:U_m}. We rank positions by each score separately, keep the top-$k_c*N$ (with $N$ denoting the number of visual tokens) under each, and merge the two sets into the IVC token set:
\begin{equation}
\mathcal{I}_{\text{ivc}} = \arg\text{TopK}(\{V(m)\}, \; k_c*N) \; \cup \; \arg\text{TopK}(\{U(m)\}, \; k_c*N).
\label{eq:ivc_set}
\end{equation}

\medskip
\noindent
\textbf{Foreground Token Selection}\; We employ a two-stage procedure to identify foreground tokens. A common strategy ranks visual tokens by their raw attention score with text tokens, treating higher attention as stronger semantic relevance. However, attention scores in Eq.~\eqref{eq:relative_attention} are affected by relative token positions. Prior work~\cite{zhang2024treat,zhang2024beyond,luan2025multi} confirms the resulting bias, \emph{showing that text tokens favor visual tokens that are spatially close over ones that are semantically relevant}. We sidestep this bias by scoring similarity between value vectors (\textbf{V}) instead of attention logits, since value vectors carry no positional embedding.

\textbf{Stage 1: Semantic Seed Identification.} Let $\mathbf{V}_{\text{text}} \in \mathbb{R}^{L \times D}$ and $\mathbf{V}_{\text{img}} \in \mathbb{R}^{N \times D}$ denote value vectors of $L$ text and $N$ visual tokens with hidden dimension $D$.  We first pick a small set of \emph{semantic seeds}: visual tokens that align strongly with the prompt. Each visual token gets a relevance score, obtained by averaging its normalized attention from every text token:
\begin{equation}
s_n = \frac{1}{L}\sum_{l=1}^{L} \operatorname*{softmax}_{n}\!\Big(\frac{\mathbf{v}^{\text{text}}_l \cdot \mathbf{v}^{\text{img}}_{n}}{\sqrt{D}}\Big), \quad n=1,\dots,N,
\label{eq:sn}
\end{equation}
where $\operatorname*{softmax}_{n}(\cdot)$ normalizes over the $N$ visual tokens. So the inner term is one text token's attention distribution over the image. The outer average combines these distributions across all $L$ text tokens. We keep the top $k_s = 1\%$ of visual tokens ranked by the score in Eq.~\eqref{eq:sn} as the seed set $\mathcal{I}_{\mathrm{seed}}$.


\textbf{Stage 2: Contextual Foreground Refinement.} Semantic seeds may only partially cover complex objects. To better capture the full foreground, we enlarge the query set with both the text tokens and the selected seeds: $\mathbf{V}_{\text{query}} = \mathbf{V}_{\text{text}} \cup \{\mathbf{v}^{\text{img}}_j\}_{j \in \mathcal{I}_{\text{seed}}}$. Denote by $\mathbf{V}_{\text{query}} \in \mathbb{R}^{(L+\lceil{k_s*N\rceil}) \times D}$ the stacked value vectors of this enlarged set. Similar to Eq.~\eqref{eq:sn}, for each visual token $n$, the refinement score $f_n$ averages its normalized attention over every query token:
\begin{equation}
f_n = \frac{1}{L+\lceil{k_s*N\rceil}}\sum_{q=1}^{L+\lceil{k_s*N\rceil}} \operatorname*{softmax}_{n}\!\Big(\frac{\mathbf{v}^{\text{query}}_q \cdot \mathbf{v}^{\text{img}}_{n}}{\sqrt{D}}\Big),
    \label{eq:refinement_score}
\end{equation}
We keep the top-$k_f*N$ tokens ranked by $\{f_n\}_{n=1}^{N}$ as the foreground set $\mathcal{I}_{\text{fg}}$. The resulting tokens are thus backed by both textual semantics and salient visual content. Combined with the IVC set, the full retained set is $\mathcal{I}_{\text{selected}} = \mathcal{I}_{\text{ivc}}\cup \mathcal{I}_{\text{fg}}$. The full procedure is summarized in Algorithm~\ref{alg:ivc_pruning}.
\begin{algorithm}[t]
\caption{The full
procedure of token selection in IVC-Prune}
\label{alg:ivc_pruning}
\begin{algorithmic}[1]
\REQUIRE $\mathbf{V}_{\text{text}} \in \mathbb{R}^{L \times D}$, $\mathbf{V}_{\text{img}} \in \mathbb{R}^{N \times D}$, $k_c$, $k_f$, $\{\theta_k\}$

\vspace{0.1em}
\ENSURE $\mathcal{I}_{\text{selected}} \subseteq \{1, 2, \ldots, N\}$

\vspace{0.3em}
\textbf{// IVC token selection}
\vspace{0.3em}
\STATE $V(m) = \sum_{k=0}^{d/2-1} \cos(m \theta_k)$, $U(m) = \sum_{k=0}^{d/2-1} \sin(m \theta_k)$ for $m \in [1,N]$
\vspace{0.1em}
\STATE $\mathcal{I}_v \leftarrow \arg\text{TopK}(\{V(m)\}, k_c*N)$
\vspace{0.1em}
\STATE $\mathcal{I}_u \leftarrow \arg\text{TopK}(\{U(m)\}, k_c*N)$
\vspace{0.1em}
\STATE $\mathcal{I}_{\text{ivc}} \leftarrow \mathcal{I}_v \cup \mathcal{I}_u$

\vspace{0.3em}
\textbf{// Semantic seed identification}
\vspace{0.3em}
\STATE $\mathbf{A}_{\text{seed}} = \frac{\mathbf{V}_{\text{text}} \mathbf{V}_{\text{img}}^T}{\sqrt{D}} \in \mathbb{R}^{L \times N}$
\vspace{0.1em}
\STATE $\mathbf{A}_{\text{seed}} \leftarrow \operatorname{Softmax}(\mathbf{A}_{\text{seed}}, \; \text{dim}=1)$
\vspace{0.1em}
\STATE $\mathbf{s} = \operatorname{Mean}(\mathbf{A}_{\text{seed}}, \;\text{dim}=0)$
\vspace{0.1em}
\STATE $\mathcal{I}_{\text{seed}} \leftarrow \arg\text{TopK}(\mathbf{s}, k_s*N )$, $k_s = 0.01$

\vspace{0.3em}
\textbf{// Foreground refinement}
\vspace{0.3em}
\STATE $\mathbf{V}_{\text{query}} \leftarrow [\mathbf{V}_{\text{text}}; \mathbf{V}_{\text{img}}[\mathcal{I}_{\text{seed}}, :]]$
\vspace{0.1em}
\STATE $\mathbf{f} = \operatorname{Mean}(\operatorname{Softmax}( \frac{\mathbf{V}_{\text{query}} \cdot \mathbf{V}_{\text{img}}^T}{\sqrt{D}}))$
\vspace{0.1em}
\STATE $\mathcal{I}_{\text{fg}} \leftarrow \arg\text{TopK}(\mathbf{f}, k_f*N)$

\vspace{0.3em}
\RETURN $\mathcal{I}_{\text{selected}}  =  \mathcal{I}_{\text{ivc}} \cup \mathcal{I}_{\text{fg}}  $ 
\end{algorithmic}
\end{algorithm}

\begin{figure}[t]
    \centering
    \includegraphics[width=1\linewidth]{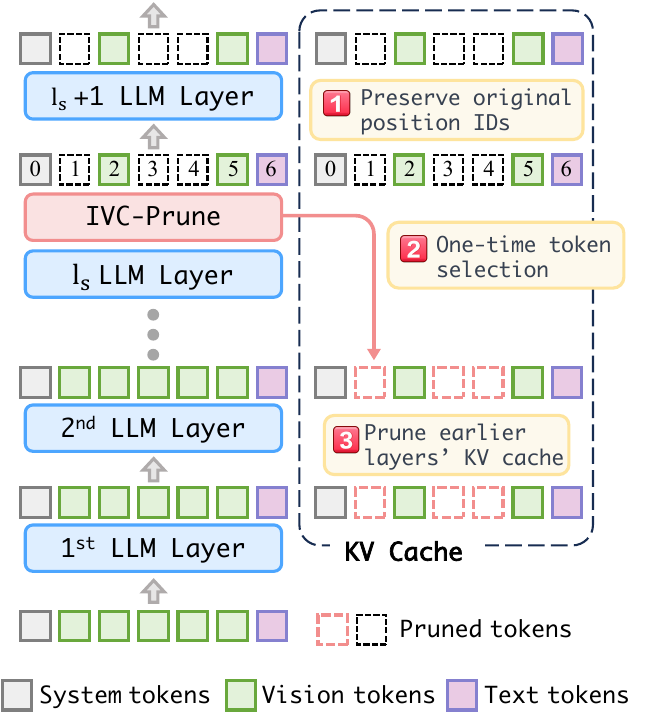}

\caption{
Illustration of the IVC-Prune strategy. 
Token selection is performed once at layer $l_s$ on visual tokens, while preserving their original position IDs. The selection decision prunes the corresponding tokens from the KV caches of all earlier layers and is used for all subsequent layers.
}

    \label{fig:ivc-prune}
\end{figure}

\medskip
\noindent
\textbf{Pruning Strategy}\; Choosing which layer to prune at is a key design decision. Prior work reports that \emph{LVLMs are sensitive to token removal in early layers}~\cite{Xing_2025_CVPR, ye2025atp}. Our experiments point to a different cause: the sensitivity mainly comes from losing IVC tokens, not from pruning at an early layer per se. Both Fig.~\ref{fig:intro-figure} and Tab.~\ref{tab:detailed_only_foreground} show stable performance under pruning at every layer, so long as both IVC tokens and foreground are retained. Moreover, consistent with recent findings~\cite{shao2025growing, zhang2025vscan}, we observe that \emph{attention patterns in intermediate layers are most sensitive to prompt semantics}, whereas shallow and late layers exhibit weaker prompt dependence. Guided by this, as illustrated in Fig.~\ref{fig:ivc-prune}, we determine the retained token set once at a selected intermediate layer denoted by $l_s$, while preserving the original position IDs. The selection is then applied to prune the KV caches in all earlier layers, and is also used in all subsequent layers. This strategy provides three benefits: (1) minimal overhead from a single pruning operation, (2) shallow layers no longer make a poor selection that corrupts everything downstream, and (3) maximized KV cache reduction for enhanced decoding efficiency.

\subsection{IVC-Prune+: Extension to Video Inputs}
\label{sec:video_extension}
Modern LVLMs (\eg, Qwen2.5-VL, Qwen3-VL) commonly process video with a multimodal RoPE~\cite{bai2025qwen2} spanning temporal (T), height (H), and width (W) dimensions. To accommodate this additional temporal axis, we extend both our IVC and foreground token selection mechanisms.

To adapt IVC token selection defined in  Eq.~\eqref{eq:ivc_set}, we propose a two-stage strategy: we first rank and filter frames based on their temporal (T) scores, keeping the top $k_t = 10\%$ of frames  as the retained set $\mathcal{T}_{\text{ret}}$, and subsequently perform spatial (H, W) anchor selection independently within each retained frame, keeping the top-$k_c*N/|\mathcal{T}_{\text{ret}}|$ tokens per frame so that the total IVC budget across all retained frames remains fixed at $k_c*N$. This approach extracts IVC tokens with high coordinate scores across all three dimensions (T, H, W)  while preventing a few densely sampled frames from exhausting the token budget.

\medskip
\noindent
Similarly, we adapt the foreground selection to respect frame identity. Rather than populating $\mathcal{I}_{\text{fg}}$ through a single global ranking of all tokens $\{f_n\}$, we allocate the foreground budget across frames proportionally to the number of semantic seeds $\mathcal{I}_{\text{seed}}$ contained in each frame: let $c_t$ denote the number of seeds falling in frame $t$. Then, frame $t$ receives a local ratio $k_f^{(t)} = k_f \cdot c_t / \sum_{t'} c_{t'}$. Consequently, frames ignored by the model's attention receive zero quota. Within each frame, the top-$\min(k_f^{(t)}*N,\, N/T)$ (with $T$ denoting the number of video frames) tokens are selected by a composite score that combines global text-relevance with an anchor-relevance term computed solely from that frame's local seed tokens, where the $\min$ caps the per-frame selection at the (average) number of tokens available in a single frame. This frame-aware allocation prevents a minority of highly scored frames from dominating the budget, yielding a more balanced, query-relevant coverage across the video. The complete pipeline is detailed in Algorithm~\ref{alg:ivc_pruning_video}.
\begin{algorithm}[t]
\caption{IVC-Prune+ for Video Inputs}
\label{alg:ivc_pruning_video}
\begin{algorithmic}[1]
\REQUIRE $\mathbf{V}_{\text{text}} \in \mathbb{R}^{L \times D}$, $\mathbf{V}_{\text{video}} = \{\mathbf{V}^{(t)}_{\text{img}}\}_{t=1}^{T}$, \\
  \hspace*{2.5em} $k_t$, \hspace*{0.2em}$k_c$, \hspace*{0.2em}$k_f$, \hspace*{0.2em}$\{\theta_k\}$

\vspace{0.1em}
\ENSURE $\mathcal{I}_{\text{selected}} \subseteq \{1, 2, \ldots, N\}$

\vspace{0.3em}
\textbf{// Temporal frame filtering}
\vspace{0.3em}
\STATE $V(t) = \sum_{k} \cos(t\theta_k)$, $U(t) = \sum_{k} \sin(t\theta_k)$ for $t \in [1,T]$
\vspace{0.1em}
\STATE $\mathcal{T}_{\text{ret}} \leftarrow \arg\text{TopK}(\{V(t)\}, k_t*T)$ \\
  \hspace*{2.5em} $\cup\; \arg\text{TopK}(\{U(t)\}, k_t*T)$, $k_t = 0.1$

\vspace{0.3em}
\textbf{// IVC token selection within retained frames}
\vspace{0.3em}
\STATE $\mathcal{I}_{\text{ivc}} \leftarrow \emptyset$
\FOR{$t \in \mathcal{T}_{\text{ret}}$}
\STATE $V(m) = \sum_{k} \cos(m\theta_k)$, $U(m) = \sum_{k} \sin(m\theta_k)$ for $m \in \mathbf{V}^{(t)}_{\text{img}}$
\vspace{0.1em}
\STATE $\mathcal{I}_{\text{ivc}} \leftarrow \mathcal{I}_{\text{ivc}} \cup \arg\text{TopK}(\{V(m)\}, k_c*N/|\mathcal{T}_{\text{ret}}|) \cup \arg\text{TopK}(\{U(m)\}, k_c*N/|\mathcal{T}_{\text{ret}}|)$
\ENDFOR

\vspace{0.3em}
\textbf{// Semantic seed identification}
\vspace{0.3em}
\STATE $\mathbf{A}_{\text{seed}} = \frac{\mathbf{V}_{\text{text}} \mathbf{V}_{\text{video}}^T}{\sqrt{D}} \in \mathbb{R}^{L \times N}$
\vspace{0.1em}
\STATE $\mathbf{A}_{\text{seed}} \leftarrow \operatorname{Softmax}(\mathbf{A}_{\text{seed}}, \; \text{dim}=1)$
\vspace{0.1em}
\STATE $\mathbf{s} = \operatorname{Mean}(\mathbf{A}_{\text{seed}}, \;\text{dim}=0)$
\vspace{0.1em}
\STATE $\mathcal{I}_{\text{seed}} \leftarrow \arg\text{TopK}(\mathbf{s}, k_s*N)$, $k_s = 0.01$

\vspace{0.3em}
\textbf{// Frame-aware foreground refinement}
\vspace{0.3em}
\STATE $c_t \leftarrow |\{j \in \mathcal{I}_{\text{seed}} : \mathrm{fr}(j) = t\}|$ for $t \in [1,T]$
\vspace{0.1em}
\STATE $k_f^{(t)} \leftarrow k_f \cdot c_t \big/ \textstyle\sum_{t'} c_{t'}$
\vspace{0.1em}
\STATE $\mathcal{I}_{\text{fg}} \leftarrow \emptyset$
\FOR{$t = 1, \ldots, T$ with $k_f^{(t)} > 0$}
\STATE $\mathbf{V}_{\text{query}}^{(t)} \leftarrow [\mathbf{V}_{\text{text}}; \mathbf{V}^{(t)}_{\text{img}}[\mathcal{I}_{\text{seed}} \cap t, :]]$
\vspace{0.1em}
\STATE $\mathbf{f}^{(t)} = \operatorname{Mean}\Big(\operatorname{Softmax}\Big( \frac{\mathbf{V}_{\text{query}}^{(t)} \cdot (\mathbf{V}^{(t)}_{\text{img}})^T}{\sqrt{D}}\Big)\Big)$
\vspace{0.1em}
\STATE $\mathcal{I}_{\text{fg}} \leftarrow \mathcal{I}_{\text{fg}} \cup \arg\text{TopK}\big(\mathbf{f}^{(t)},\, \min(k_f^{(t)}*N,\, N/T)\big)$
\ENDFOR

\vspace{0.3em}
\RETURN $\mathcal{I}_{\text{selected}} = \mathcal{I}_{\text{ivc}} \cup \mathcal{I}_{\text{fg}}$
\end{algorithmic}
\end{algorithm}

\section{Experiments}

\subsection{Experimental Settings}
\label{sec:exp_details}

\textbf{Benchmarks.}\; We evaluate the models across a diverse set of tasks, covering:
\begin{itemize}
    \raggedright
    \item \textbf{Visual Grounding}: RefCOCO, RefCOCO+~\cite{refcoco}, and RefCOCOg~\cite{refcocog}.
    
    \item \textbf{General VQA}: SEEDBench (SEED)~\cite{li2023seed}, MMBench\textsubscript{DEV\_EN\_V11} (MMB\textsubscript{EN}), MMBench\textsubscript{DEV\_CN\_V11} (MMB\textsubscript{CN})~\cite{liu2024mmbench}, MMStar (MMS)~\cite{chen2024we}, and MME~\cite{chaoyou2023mme} for {General Reasoning}; POPE~\cite{li2023evaluating} and HallusionBench (HallB)~\cite{guan2024hallusionbench} for {Hallucination Evaluation}; RealWorldQA (RWQA)~\cite{rwqa} for {Real-world Comprehension}; TextVQA (TVQA)~\cite{singh2019towards} for visual text reasoning, AI2D~\cite{kembhavi2016diagram} for scientific diagram reading; ScienceQA (SQA)~\cite{lu2022learn} for science question answering.
    \item \textbf{Video Understanding}: MVBench~\cite{li2024mvbench}, Video-MME~\cite{fu2025video}, MLVU~\cite{Zhou_2025_CVPR}, and LongVideoBench (LVBench)~\cite{wu2024longvideobench}.
    \item \textbf{OCR}:  DocVQA~\cite{Mathew_2021_WACV}, InfoVQA~\cite{Mathew_2022_WACV}, and OCRBench~\cite{liu2024ocrbench}.
\end{itemize}

For all benchmarks, we follow the standardized evaluation protocol adopted in VLMEvalKit framework~\cite{duan2024vlmevalkit}, employing GPT-4.1 as the judge model for question-answer scoring. For GQA\textsubscript{choose all}~\cite{zhang2025cross}, we report performance on the \textit{ChooseAttr}, \textit{ChooseCat}, and \textit{ChooseRel} subsets.

\begin{figure}[t]
    \centering
    \includegraphics[width=1\linewidth]{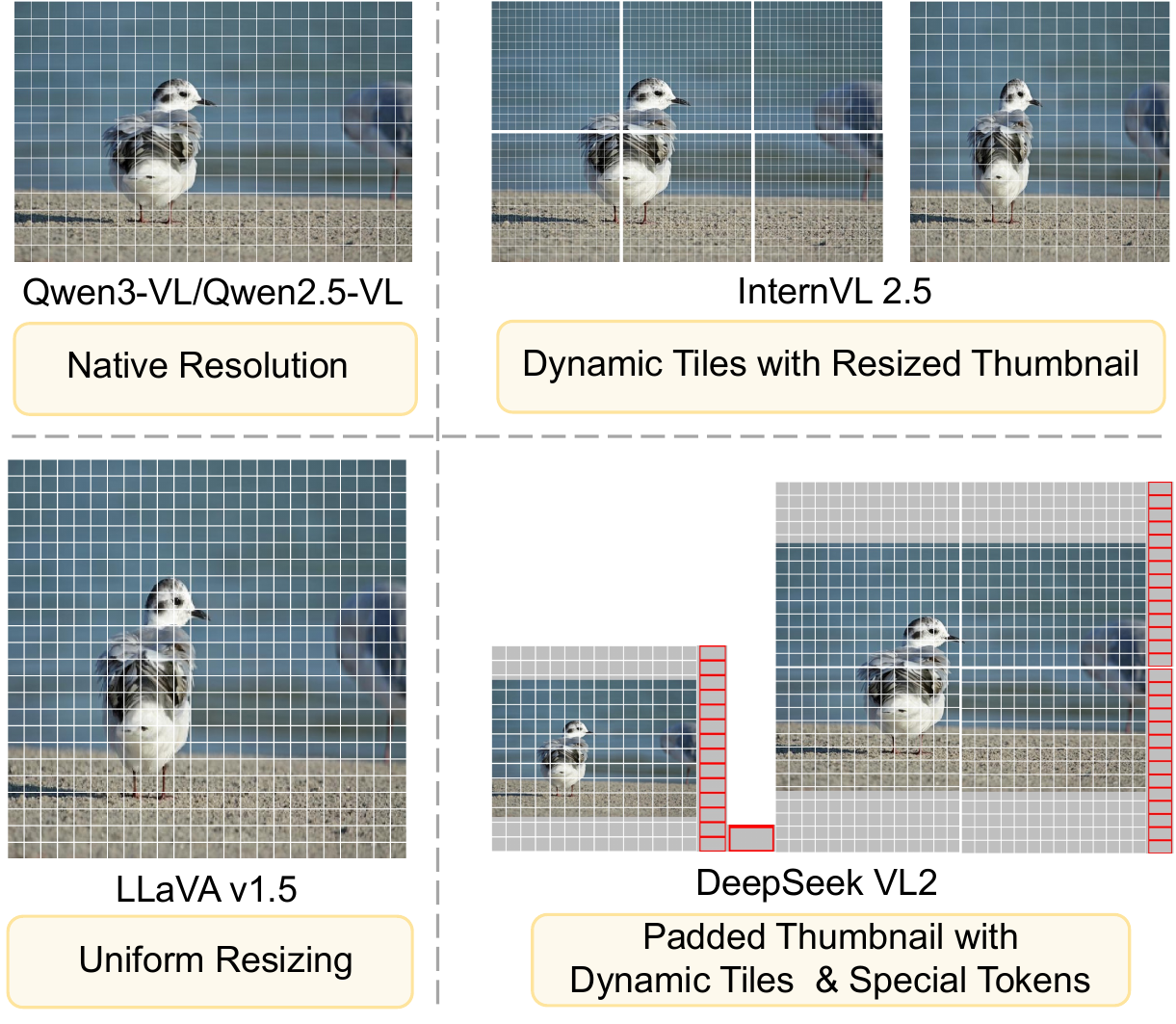}
    \caption{Comparison of image preprocessing strategies in different LVLMs. White squares represent image tokens. Red squares indicate special tokens introduced in DeepSeek-VL2.}
    \label{fig:image_preprocessing}
\end{figure}

\medskip
\noindent
\textbf{Architectures.}\; We evaluate IVC-Prune on five representative open-source LVLMs: Qwen3-VL~\cite{Qwen3-VL}, Qwen2.5-VL (native resolution)~\cite{bai2025qwen2}, InternVL-2.5 (dynamic resolution)~\cite{chen2024internvl25}, DeepSeek-VL2 (dynamic resolution, MoE)~\cite{wu2024deepseek}, and LLaVA-v1.5 (fixed resolution)~\cite{liu2023visual}. These architectures adopt distinct image preprocessing pipelines, as illustrated in Fig.~\ref{fig:image_preprocessing}; consequently, the application of IVC-Prune requires minor model-specific adjustments detailed below.

\medskip
\noindent
\textbf{Implementation Details.} We reproduce FastV~\cite{chen2024image}, Window FastV (W-FastV)~\cite{wen2025token}, PDrop~\cite{Xing_2025_CVPR}, and VScan~\cite{zhang2025vscan} with their default settings. For the token budget in our IVC-Prune, except LLaVA-v1.5-7B, we fix $k_c = 10\%$ and assign the remaining budget to foreground tokens $k_f$, giving an average preservation rate of $50\%$. For LLaVA-v1.5-7B, similarly, we fix $k_c = 5\%$ and preserve 28\% tokens (following the other methods). For IVC-Prune+ applied to video inputs, we fix $k_c = 1\%$ and preserve 10\% tokens. 
The pruning layer~$l_s$ in our method is chosen once, based on empirical performance on a small subset of RefCOCO\textsubscript{testA} (POPE for LLaVA v1.5), and then held fixed across all experiments.
The model-specific chosen layer and adaptation are listed below:
\begin{itemize}
    \raggedright
    \item \textbf{Qwen3-VL~\cite{Qwen3-VL}:} Layer 20 in the 8B model (36 layers in total).
    \item \textbf{Qwen2.5-VL~\cite{bai2025qwen2}:} Layer 16 in the 7B model (28 layers in total), layer 22 in the 3B model (32 layers in total), and layer 35 in the 32B model (64 layers in total).
    \item \textbf{InternVL~2.5~\cite{chen2024internvl25}:} Layer 16 (32 layers in total). We first prune the thumbnail image, then map the resulting foreground tokens onto the corresponding positions in the tiled images. IVC tokens are computed independently for the thumbnail and for each tile.
    \item \textbf{DeepSeek-VL2~\cite{wu2024deepseek}:} Layer 17 (27 layers in total). As with InternVL~2.5, we prune the thumbnail first (excluding padding) and map the foreground tokens to the tiles. As DeepSeek-VL2 separates tile lines with special tokens, we select IVC tokens line-by-line while keeping every special token. Layer 0 is left unpruned, since DeepSeek-VL2 depends on its KV-cache length there to manage the prefilling stage.
    \item \textbf{LLaVA~v1.5~\cite{liu2023visual}:} Layer 15 (32 layers in total). 
\end{itemize}

\begin{table*}[t]
    \centering
    \small
    \caption{Results on visual grounding benchmarks across different LVLMs and token pruning methods. ``Average Tokens'' is the percentage of visual tokens retained in the KV-cache after pruning. \textbf{Bold}: Best. \underline{Underline}: Second best.}
  \begin{tabular}{clr|cccccccc|r}
      \toprule
      \multirow{2}{*}{\textbf{Model}} & \multirow{2}{*}{\textbf{Method}} & \textbf{Average} & 
      \multicolumn{3}{c}{\textbf{RefCOCO}} & 
      \multicolumn{3}{c}{\textbf{RefCOCO+}} & 
      \multicolumn{2}{c|}{\textbf{RefCOCOg}} & \multicolumn{1}{c}{\multirow{2}{*}{\textbf{Rel. Avg.}}} \\
      \cmidrule(lr){4-6} \cmidrule(lr){7-9} \cmidrule(lr){10-11}
  
      & & \textbf{Tokens $\downarrow$}  & testA & testB  & val  & testA & testB & val  & test & val & \\
      \midrule
  
      \multirow{6}{*}{\makecell{\textbf{Qwen3-VL} \\ \textbf{8B}~\cite{Qwen3-VL}}} & \cellcolor{gray!15}Vanilla & \cellcolor{gray!15}100\% & \cellcolor{gray!15}93.3 & \cellcolor{gray!15}88.0 & \cellcolor{gray!15}91.1 & \cellcolor{gray!15}90.5 & \cellcolor{gray!15}80.7 & \cellcolor{gray!15}86.4 & \cellcolor{gray!15}88.6  & \cellcolor{gray!15}88.0   & \cellcolor{gray!15} 100.0\% \\
  
      & FastV~\cite{chen2024image}  & 53\% & 83.4 & 80.0 & 81.8 & 77.6 & 71.2 & 73.9 & 77.1 & 77.1 & 88.0\% \\
       & Win. FastV~\cite{wen2025token}  & 53\% & \uline{90.4} & \uline{84.5} & \uline{87.2} & \uline{85.8} & \uline{76.2} & \uline{80.5} & \uline{84.6} & \uline{84.8} & \uline{95.4\%} \\
  
      & PDrop~\cite{Xing_2025_CVPR}  & 50\% & 79.0 & 70.4 & 75.0 & 72.6 & 63.8 & 68.8 & 75.3 & 76.0 & 82.2\% \\
       & VScan~\cite{zhang2025vscan}  & 50\% & 88.3 & 83.2 & 85.1 & 83.4 & 75.2 & 77.9 & 82.2 & 82.1 & 93.0\% \\ 
      & IVC-Prune & 50\% & \textbf{93.1} & \textbf{87.4} & \textbf{90.5} & \textbf{90.0} & \textbf{80.3} & \textbf{86.0} & \textbf{88.2} & \textbf{87.6} & \textbf{99.5\%} \\
  
      \midrule

      \multirow{6}{*}{\makecell{\textbf{Qwen2.5-VL} \\ \textbf{7B}~\cite{bai2025qwen2}}} & \cellcolor{gray!15}Vanilla & \cellcolor{gray!15}100\% & \cellcolor{gray!15}92.2 & \cellcolor{gray!15}84.7 & \cellcolor{gray!15}89.6 & \cellcolor{gray!15}88.0 & \cellcolor{gray!15}74.3 & \cellcolor{gray!15}82.8 & \cellcolor{gray!15}86.9 & \cellcolor{gray!15}86.8  & \cellcolor{gray!15} 100.0\% \\
      
      & FastV~\cite{chen2024image}  & 54\% & 74.4 & 76.5 & 75.4 & 68.9 & 66.8 & 67.7 & 75.3 & 74.8 & 84.7\% \\
       & Win. FastV~\cite{wen2025token}  & 54\% & 82.9 & 79.8 & 81.8 & 77.4 & 69.0 & 74.0 & 79.2 & 79.5 & 91.0\% \\
  
      & PDrop~\cite{Xing_2025_CVPR}  & 61\% & 77.6 & 59.1  & 68.7  & 72.1 & 50.1 & 62.6 & 63.7 & 64.4 & 75.4\% \\
       &  VScan~\cite{zhang2025vscan} & 50\%	 &  \uline{90.2} &  \uline{82.2} &  \uline{86.7}	 &  \uline{84.6} &  \uline{70.6} &  \uline{79.0} &  \uline{83.6} &  \uline{83.9} &  \uline{96.4\%} \\
      & IVC-Prune &  50\% &  \textbf{92.0} &  \textbf{84.5} &  \textbf{89.3} &  \textbf{87.4} &  \textbf{74.1} &  \textbf{82.4} &  \textbf{86.5} &  \textbf{86.5} &  \textbf{99.6\%} \\
      \midrule

      \multirow{6}{*}{\makecell{\textbf{InternVL 2.5} \\ \textbf{8B}~\cite{chen2024internvl25}}} & \cellcolor{gray!15}Vanilla & \cellcolor{gray!15}100\% & \cellcolor{gray!15}94.7 & \cellcolor{gray!15}86.0 & \cellcolor{gray!15}90.3 & \cellcolor{gray!15}91.5 & \cellcolor{gray!15}78.7 & \cellcolor{gray!15}85.1 & \cellcolor{gray!15}87.6 & \cellcolor{gray!15}87.1 & \cellcolor{gray!15} 100.0\% \\
      & FastV~\cite{chen2024image}  & 53\% & 87.0 & 77.6 & 81.6 & 82.6 & 70.7 & 76.1 & 77.9 & 78.5 & 90.1\% \\
       &  Win. FastV~\cite{wen2025token}	 & 53\%	 & 82.9 & 	73.6	 & 78.8 & 	80.1 & 	66.6 & 	73.5 & 	74.4	 & 73.4	 & 86.0\% \\
      
      & PDrop~\cite{Xing_2025_CVPR}  & 56\% & 85.0 & 77.8 & 80.8 & 80.9 & 69.9 & 75.1 & 77.7 & 77.0 & 89.0\% \\
       & VScan~\cite{zhang2025vscan}  & 50\% & \uline{87.5} & \uline{78.4} & \uline{83.2} & \uline{84.1} & \uline{70.8} & \uline{77.9} & \uline{82.0} & \uline{81.3} & \uline{92.0\%} \\ 
  
      &  IVC-Prune &  50\% &  \textbf{94.2} &  \textbf{85.7} &  \textbf{90.3} & \textbf{91.1} & \textbf{78.2} & \textbf{84.8} &  \textbf{86.9}& \textbf{86.4} &  \textbf{99.5\%} \\
      \midrule
  
      \multirow{6}{*}{\makecell{\textbf{DeepSeek-VL2} \\ \textbf{Small-16B}~\cite{wu2024deepseek}}} & \cellcolor{gray!15}Vanilla & \cellcolor{gray!15}100\% & \cellcolor{gray!15}96.5 & \cellcolor{gray!15}92.6 & \cellcolor{gray!15}95.2 & \cellcolor{gray!15}94.7 & \cellcolor{gray!15}87.9 & \cellcolor{gray!15}91.4 & \cellcolor{gray!15}93.3 & \cellcolor{gray!15}93.2 & \cellcolor{gray!15} 100.0\% \\
          & FastV~\cite{chen2024image}  & 54\% & 94.4 & 89.5 & 92.6 & 91.8 & 83.6 & 87.8 & 90.6 & 90.4 & 96.7\% \\
    & Win. FastV~\cite{wen2025token}  & 	54\%	  & 95.0  & 	\uline{90.4}  & 	\uline{93.6}	  & 92.5  & 	\uline{85.2}  & \uline{89.2}	  & 91.3  & 	90.9  & 	\uline{97.7\%} \\
      & PDrop~\cite{Xing_2025_CVPR}  & 57\% & \uline{95.7} & 89.1 & 93.0 & \uline{93.7} & 84.5 & 89.0 & \uline{91.5} & \uline{91.3} & 97.7\% \\
       & VScan~\cite{zhang2025vscan}  & 50\% & 94.8 & 88.9 & 92.2 & 92.4 & 83.7 & 88.2 & 90.3 & 90.4 & 96.8\% \\ 
  
      &  IVC-Prune &  52\% & \textbf{96.0} &  \textbf{91.8} &  \textbf{94.5} &  \textbf{94.0} & \textbf{ 86.6} & \textbf{ 90.3} &  \textbf{92.4} &  \textbf{92.2} &   \textbf{99.0\%} \\

      \bottomrule
    \end{tabular}
    \label{tab:grounding}
  \end{table*}

\begin{table*}[t]
    \centering
    \small
    \setlength{\tabcolsep}{1.5pt}
  
  \caption{Results on general VQA benchmarks covering reasoning, hallucination, real-world comprehension, visual text reasoning, scientific diagram reading, and science QA. ``A. T.'' denotes ``Average Tokens''. \textcolor{green!50!black}{\cellcolor{green!15}{Green}} cells surpass the Vanilla method.}
  
  \begin{tabular}{@{}c@{\hspace{5.5pt}}l@{\hspace{-0.5pt}}r|c@{\hspace{1pt}}ccccccc@{\hspace{1pt}}c@{\hspace{1pt}}cc|r@{}}
      \toprule
  
  \textbf{Model} & \textbf{Method} & \textbf{A. T.$\downarrow$} & \textbf{SEED} & \textbf{MMB\textsubscript{EN}} & \textbf{MMB\textsubscript{CN}} & \textbf{MMS} &  \textbf{RWQA} & \textbf{MME} & \textbf{POPE} & \textbf{HallB}  &\textbf{TVQA}  & \textbf{AI2D} & \textbf{SciQA} & \textbf{Rel. Avg.} \\
      \midrule
  
      \multirow{6}{*}{\makecell{\textbf{Qwen3-VL} \\ \textbf{8B}~\cite{Qwen3-VL}}} & \cellcolor{gray!15}Vanilla & \cellcolor{gray!15}100\% & \cellcolor{gray!15}77.3 & \cellcolor{gray!15}85.0 & \cellcolor{gray!15}84.4 & \cellcolor{gray!15}65.2 & \cellcolor{gray!15}71.5 & \cellcolor{gray!15}2380.9 & \cellcolor{gray!15}88.1 & \cellcolor{gray!15}57.4 & \cellcolor{gray!15}83.3 & \cellcolor{gray!15}85.9 & \cellcolor{gray!15}94.2 & \cellcolor{gray!15}100.0\% \\
  
      & FastV~\cite{chen2024image} & 53\% & 73.1 & 77.4 & 76.9 & 55.3 & 64.0 & 2048.9 & 85.1 & 46.4 & 56.9 & 78.6 & 83.4 & 87.5\% \\
      & Win. FastV~\cite{wen2025token} & 53\% & \uline{74.8} & 80.5 & \uline{80.6} & \uline{60.1} & 69.8 & \uline{2226.8} & 87.2 & \uline{55.2} & 78.4 & \uline{80.5} & \uline{89.9} & \uline{95.3\%} \\
      & PDrop~\cite{Xing_2025_CVPR} & 50\% & 74.4 & 78.6 & 78.1 & 58.1 & 69.8 & 2116.7 & \uline{87.7} & 53.2 & 73.0 & 80.2 & 89.3 & 93.2\% \\
      & VScan~\cite{zhang2025vscan} & 50\% & 74.7 & \uline{81.1} & 79.8 & 58.5 & \uline{70.6} & 2175.6 & \uline{87.7} & \uline{55.2} & \uline{80.8} & 80.3 & 88.2 & 95.1\% \\
      & IVC-Prune & 50\% & \better{\textbf{77.5}} & \textbf{85.0} & \textbf{84.4} & \textbf{64.8} & \better{\textbf{71.9}} & \textbf{2376.0} & \textbf{88.1} & \textbf{56.8} & \textbf{83.1} & \textbf{85.7} & \textbf{94.2} & \textbf{99.9\%} \\
      \midrule
  
      \multirow{6}{*}{\makecell{\textbf{Qwen2.5-VL} \\ \textbf{7B}~\cite{bai2025qwen2}}} & \cellcolor{gray!15}Vanilla & \cellcolor{gray!15}100\% & \cellcolor{gray!15}76.7 & \cellcolor{gray!15}82.4 & \cellcolor{gray!15}81.4 & \cellcolor{gray!15}64.2 & \cellcolor{gray!15}67.8 & \cellcolor{gray!15}2310.6 & \cellcolor{gray!15}86.9 & \cellcolor{gray!15}51.5 & \cellcolor{gray!15}84.9 & \cellcolor{gray!15}83.8 & \cellcolor{gray!15}88.7 & \cellcolor{gray!15}100.0\% \\
  
      & FastV~\cite{chen2024image} & 54\% & 72.9 & 80.5 & 80.0 & 59.8 & \better{\textbf{68.5}} & 2242.5 & 86.2 & \better{54.3} & \textbf{84.7} & 81.6 & 85.8 & 98.3\% \\
      & Win. FastV~\cite{wen2025token} & 54\% & 73.9 & \uline{80.6} & \uline{80.7} & 58.1 & 67.4 & 2235.5 & 85.9 & 49.4 & 83.9 & \uline{81.8} & 86.2 & 97.1\% \\
      & PDrop~\cite{Xing_2025_CVPR} & 61\% & 74.0 & 78.9 & 79.5 & 57.9 & 66.0 & \textbf{2309.7} & 85.7 & \better{53.3} & 83.9 & 81.2 & \textbf{87.5} & 97.6\% \\
      & VScan~\cite{zhang2025vscan} & 50\% & \uline{74.8} & \uline{80.6} & 79.5 & \uline{59.9} & \better{\uline{68.4}} & 2285.0 & \better{\uline{87.3}} & \better{\textbf{56.5}} & 84.3 & 79.1 & 86.9 & \uline{98.9\%} \\
      & IVC-Prune & 50\% & \textbf{76.7} & \better{\textbf{82.6}} & \better{\textbf{82.6}} & \textbf{62.9} & \better{68.2} & \uline{2303.1} & \better{\textbf{87.6}} & \better{\uline{54.8}} & \uline{84.4} & \better{\textbf{84.2}} & \uline{87.0} & \better{\textbf{100.5\%}} \\
      \midrule
  
      \multirow{6}{*}{\makecell{\textbf{InternVL 2.5} \\ \textbf{8B}~\cite{chen2024internvl25}}} & \cellcolor{gray!15}Vanilla & \cellcolor{gray!15}100\% & \cellcolor{gray!15}77.1 & \cellcolor{gray!15}83.2 & \cellcolor{gray!15}82.9 & \cellcolor{gray!15}62.7 & \cellcolor{gray!15}69.4 & \cellcolor{gray!15}2344.0 & \cellcolor{gray!15}89.0 & \cellcolor{gray!15}50.8 & \cellcolor{gray!15}79.0 & \cellcolor{gray!15}84.4 & \cellcolor{gray!15}98.1 & \cellcolor{gray!15}100.0\% \\
  
      & FastV~\cite{chen2024image} & 53\% & 74.0 & 81.6 & 80.8 & \uline{62.5} & 65.0 & 2268.3 & 86.7 & \uline{48.8} & \uline{76.8} & 83.1 & 97.4 & \uline{97.3\%} \\
      & Win. FastV~\cite{wen2025token} & 53\% & 73.9 & 82.0 & 80.8 & 57.7 & 65.8 & 2254.0 & 87.1 & 48.3 & 76.3 & 82.8 & 96.9 & 96.5\% \\
      & PDrop~\cite{Xing_2025_CVPR} & 56\% & 75.4 & \uline{82.7} & \uline{81.5} & 60.5 & 67.7 & \textbf{2316.7} & 87.8 & 47.2 & 65.0 & \uline{83.3} & \uline{97.9} & 96.4\% \\
      & VScan~\cite{zhang2025vscan} & 50\% & \uline{75.6} & 81.2 & 81.1 & 58.6 & \uline{68.1} & 2305.8 & \uline{88.4} & 48.7 & 62.6 & 81.3 & 97.6 & 95.8\% \\
      & IVC-Prune & 50\% & \textbf{77.0} & \textbf{83.0} & \better{\textbf{83.0}} & \textbf{62.6} & \better{\textbf{69.9}} & \uline{2308.2} & \textbf{88.9} & \textbf{50.2} & \textbf{78.0} & \textbf{84.3} & \better{\textbf{98.2}} & \textbf{99.7\%} \\
      \midrule
  
      \multirow{6}{*}{\makecell{\textbf{DeepSeek-VL2} \\ \textbf{Small-16B}~\cite{wu2024deepseek}}} & \cellcolor{gray!15}Vanilla & \cellcolor{gray!15}100\% & \cellcolor{gray!15}76.9 & \cellcolor{gray!15}79.2 & \cellcolor{gray!15}78.8 & \cellcolor{gray!15}57.7 & \cellcolor{gray!15}70.3 & \cellcolor{gray!15}2128.6 & \cellcolor{gray!15}89.3 & \cellcolor{gray!15}43.8 & \cellcolor{gray!15}83.4 & \cellcolor{gray!15}82.0 & \cellcolor{gray!15}96.9 & \cellcolor{gray!15}100.0\% \\
  
      & FastV~\cite{chen2024image} & 54\% & 75.6 & 78.2 & 77.9 & 55.9 & 69.0 & 2112.8 & 89.2 & 42.7 & \uline{83.1} & \uline{81.0} & \uline{96.3} & 98.7\% \\
      & Win. FastV~\cite{wen2025token} & 54\% & 76.1 & 78.3 & 77.8 & 56.2 & 68.2 & 2122.4 & 89.0 & 38.1 & 82.3 & 80.5 & 95.6 & 97.5\% \\
      & PDrop~\cite{Xing_2025_CVPR} & 57\% & \uline{76.8} & \uline{79.1} & \better{\uline{78.9}} & \uline{57.3} & \uline{69.7} & \better{\textbf{2132.5}} & \better{89.4} & \better{\textbf{44.5}} & \textbf{83.3} & \textbf{81.8} & \textbf{96.8} & \uline{100.0\%} \\
      & VScan~\cite{zhang2025vscan} & 50\% & 75.7 & 78.6 & 77.6 & 55.5 & 67.0 & 2113.2 & \better{\textbf{89.7}} & 42.2 & 81.2 & 80.1 & 95.4 & 97.9\% \\
      & IVC-Prune & 52\% & \better{\textbf{77.0}} & \better{\textbf{79.3}} & \better{\textbf{79.0}} & \textbf{57.7} & \textbf{70.3} & \better{\uline{2132.2}} & \better{\uline{89.5}} & \better{\uline{44.3}} & 83.0 & \textbf{81.8} & \textbf{96.8} & \better{\textbf{100.1\%}} \\
      \midrule
  
      \multirow{6}{*}{\makecell{\textbf{LLaVA-v1.5} \\ \textbf{7B}~\cite{liu2023visual}}} & \cellcolor{gray!15}Vanilla & \cellcolor{gray!15}100\% & \cellcolor{gray!15}64.4 & \cellcolor{gray!15}60.6 & \cellcolor{gray!15}41.3 & \cellcolor{gray!15}34.2 & \cellcolor{gray!15}54.5 & \cellcolor{gray!15}1543.1 & \cellcolor{gray!15}74.5 & \cellcolor{gray!15}25.8 & \cellcolor{gray!15}20.7 & \cellcolor{gray!15}49.1 & \cellcolor{gray!15}66.4 & \cellcolor{gray!15}100.0\% \\
  
      & FastV~\cite{chen2024image} & 30\% & 60.1 & 59.8 & 40.9 & 33.5 & 50.2 & \better{1555.2} & 73.4 & \better{\textbf{28.6}} & \better{\uline{21.0}} & 49.0 & \uline{66.3} & 99.3\% \\
      & Win. FastV~\cite{wen2025token} & 30\% & 62.2 & 60.2 & \better{41.4} & \uline{34.1} & 51.6 & \better{\textbf{1643.3}} & \better{78.2} & \better{27.4} & 19.8 & 48.8 & \textbf{66.4} & \better{100.3\%} \\
      & PDrop~\cite{Xing_2025_CVPR} & 47\% & 63.6 & 60.2 & 40.9 & 33.6 & \uline{53.7} & \better{1600.4} & \better{\textbf{79.5}} & \better{\uline{28.0}} & 18.9 & \better{\textbf{49.4}} & \uline{66.3} & \better{100.4\%} \\
      & VScan~\cite{zhang2025vscan} & 30\% & \uline{63.9} & \uline{60.5} & \better{\uline{41.6}} & 32.6 & 51.8 & \better{\uline{1637.5}} & \better{\uline{78.8}} & \better{\uline{28.0}} & \better{\uline{21.0}} & 49.0 & \textbf{66.4} & \better{\uline{101.1\%}} \\
      & IVC-Prune & 28\% & \textbf{64.4} & \textbf{60.6} & \better{\textbf{42.8}} & \better{\textbf{34.5}} & \textbf{54.5} & \better{1554.4} & \better{77.6} & \better{26.7} & \better{\textbf{21.1}} & \better{\uline{49.2}} & \textbf{66.4} & \better{\textbf{101.4\%}} \\
  
      \bottomrule
    \end{tabular}
    \label{tab:vqa}
  \end{table*}

\subsection{Main Results}
\noindent
\textbf{Results on Visual Grounding Tasks.}\; Visual grounding requires precise object localization, making it a strong testbed for spatial reasoning. Tab.~\ref{tab:grounding} shows that IVC-Prune removes roughly half of all visual tokens, yet costs only $0.5\%$, $0.4\%$, $0.5\%$, and $1.0\%$ performance degradation on Qwen3-VL, Qwen2.5-VL, InternVL~2.5, and DeepSeek-VL2, respectively. Competing methods fare far worse on the first three models: FastV~\cite{chen2024image}, PDrop~\cite{Xing_2025_CVPR}, and VScan~\cite{zhang2025vscan} lose $12.0\%$, $17.8\%$, and $7.0\%$ on Qwen3-VL; $15.3\%$, $24.6\%$, and $3.6\%$ on Qwen2.5-VL; and $9.9\%$, $11.0\%$, and $8.0\%$ on InternVL~2.5. They do comparatively better on DeepSeek-VL2 ($3.3\%$, $2.3\%$, and $3.2\%$ drops compared with 1.0\% drop for our IVC-Prune). Overall, different from the other methods, IVC-Prune holds up across LVLM architectures while removing almost 50\% visual tokens. 

\par
\medskip
\noindent
\textbf{Results on General VQA Benchmarks.}\; We test ten VQA benchmarks across five representative LVLMs (see Tab.~\ref{tab:vqa}). At a retained-token budget comparable to FastV~\cite{chen2024image} and VScan~\cite{zhang2025vscan}, IVC-Prune comes out ahead on almost every model, reaching $99.9\%$, $100.5\%$, $99.7\%$, $100.1\%$, and $101.4\%$ of vanilla performance — essentially matching or beating the unpruned model. FastV, by contrast, falls to $87.5\%$ on Qwen3-VL and $97.3\%$ on InternVL~2.5. VScan falls to $95.8\%$ on InternVL~2.5. This gap further confirms IVC-Prune's robustness across architectures.

Given the particularly strong and stable performance of all methods on LLaVA-v1.5, we further assess its behavior under extremely low token budgets, following the evaluation protocol in PDrop~\cite{Xing_2025_CVPR}. As shown in Tab.~\ref{tab:low_budget}, we evaluate three settings retaining only 33.3\%, 22.2\%, and 11.1\% of the original token budget on LLaVA-v1.5-7B. IVC-Prune exhibits remarkable robustness under these aggressive token reduction scenarios, sustaining $100.4\%$, $99.9\%$, and $99.5\%$ of the vanilla performance, respectively, while FastV and PDrop degrade sharply, dropping to $73.5\%$ and $73.1\%$ at the 11.1\% budget. This robustness highlights the method's capacity to retain critical tokens even under extremely constrained budgets.

\begin{table}[t]
    \centering
    \small
    \setlength{\tabcolsep}{5pt}
  
  \caption{Results under extremely low token budgets on LLaVA-v1.5-7B.}
  \begin{tabular}{lr|ccc|r}
      \toprule
  
   \textbf{Method} & \textbf{A. T. $\downarrow$} & \textbf{SEED} & \textbf{MMB\textsubscript{EN}} & \textbf{MMS} & \textbf{Rel. Avg.} \\
      \midrule
  
      \cellcolor{gray!15}Vanilla & \cellcolor{gray!15} 100\% & \cellcolor{gray!15}64.4 & \cellcolor{gray!15}60.6 & \cellcolor{gray!15}34.2 & \cellcolor{gray!15}100.0\% \\
  
     \midrule
  
      FastV~\cite{chen2024image}  & 33.3\% & \uline{61.2} & \uline{60.2} & \uline{33.4} & 97.3\% \\
  
      PDrop~\cite{Xing_2025_CVPR}  &  33.3\% & 60.0  & 54.6 & 31.9 & 92.2\% \\
  
      VScan~\cite{zhang2025vscan}  &  33.3\% & 64.0 & 60.6 & 33.5 & \uline{99.1\%} \\

      IVC-Prune &  33.3\%  & \better{\textbf{64.5}} & \better{\textbf{60.7}} & \better{\textbf{34.5}} & \textbf{100.4\%} \\
      \midrule
  
      FastV~\cite{chen2024image}  & 22.2\% & \uline{57.2} & \uline{58.3} & \uline{33.1} & 93.9\% \\
  
      PDrop~\cite{Xing_2025_CVPR}  &  22.2\% & 56.0 & 49.8 & 31.1 & 86.7\% \\
  
      VScan~\cite{zhang2025vscan}  &  22.2\% & 62.4 & 58.6 & 32.9 & \uline{96.6\%} \\

      IVC-Prune &  22.2\%  & \better{\textbf{64.5}} & \better{\textbf{60.7}} & \textbf{34.0} & \textbf{99.9\%} \\
  
          \midrule
  
      FastV~\cite{chen2024image}  & 11.1\% & 45.8 & \uline{40.2} & \uline{28.4} & 73.5\% \\
      PDrop~\cite{Xing_2025_CVPR}  &  11.1\% & \uline{46.3}  & 39.2 & 28.3 & 73.1\% \\
  
      VScan~\cite{zhang2025vscan}  &  11.1\% & 59.8 & 57.0 & 31.6 & \uline{93.1\%} \\

      IVC-Prune & 11.1\% & \textbf{64.2} & \textbf{60.4} &\textbf{ 33.9} & \textbf{99.5\%} \\
  
      \bottomrule
    \end{tabular}
    \label{tab:low_budget}
  
  \end{table}

\par
\medskip
\noindent
\textbf{Results on Video Understanding Benchmarks.}\; Tab.~\ref{tab:video_bench} demonstrates the effectiveness of our method on video understanding tasks across three LVLMs. Specifically, for video datasets, we apply IVC-Prune to each frame independently, retaining 50\% of visual tokens per frame. Our approach consistently matches or exceeds the vanilla model, achieving average relative scores of $102.2\%$, $100.4\%$, and $100.5\%$ on Qwen3-VL-8B, Qwen2.5-VL-7B, and InternVL~2.5-8B, respectively. In contrast, FastV~\cite{chen2024image}, PDrop~\cite{Xing_2025_CVPR}, and VScan~\cite{zhang2025vscan} degrade on most models. We further evaluate IVC-Prune+, our frame-aware video extension, under a substantially tighter budget of only 10\% tokens per video. IVC-Prune+ closely tracks vanilla with relative scores of $102.1\%$, $99.9\%$, and $99.9\%$. This confirms that IVC-Prune+'s frame-aware allocation effectively preserves query-relevant information across frames even under extreme compression.
\begin{table*}[t]
    \centering
    \small
    \caption{Evaluation results on video understanding benchmark. }
  
    \label{tab:video_bench}
      \begin{tabular}{clr| cccc c c c |r}
  
      \toprule
  
          \multirow{2}{*}{\textbf{Model}} & \multirow{2}{*}{\textbf{Method}} & \textbf{Average} & \multicolumn{4}{c}{\textbf{VideoMME}} & \multicolumn{1}{c}{\textbf{MLVU}} & \multicolumn{1}{c}{\multirow{2}{*}{\textbf{MVBench}}} & \multicolumn{1}{c|}{\multirow{2}{*}{\textbf{LVBench}}} &  \multicolumn{1}{c}{\multirow{2}{*}{\textbf{Rel. Avg.}}} \\
  
          & & \textbf{Tokens $\downarrow$}  & w/o subs  & short   & medium & long & M-Aug  & & & \\
  
      \midrule
  
        \multirow{6}{*}{\makecell{\textbf{Qwen3-VL} \\ \textbf{8B}~\cite{Qwen3-VL}}} & \cellcolor{gray!15}Vanilla & \cellcolor{gray!15}100\% & \cellcolor{gray!15}69.7 & \cellcolor{gray!15}81.2 & \cellcolor{gray!15}69.6 & \cellcolor{gray!15}58.4 & \cellcolor{gray!15}75.3 & \cellcolor{gray!15}69.0 & \cellcolor{gray!15}64.2 & \cellcolor{gray!15} 100.0\% \\
  
      & FastV~\cite{chen2024image} & 53\% & 67.7 & 77.6 & 65.6 & \better{60.0} & 73.7 & 62.8 & 61.8 & 96.4\% \\
  
      & PDrop~\cite{Xing_2025_CVPR} & 50\% & \better{70.5} & 80.4 & \better{69.9} & \better{61.1} & \better{76.4} & 68.3 & 63.4 & \better{100.6\%} \\
      & VScan~\cite{zhang2025vscan} & 50\% & \better{70.4} & 80.2 & 69.1 & \better{\textbf{61.9}} & \better{76.9}  & 68.8 & 63.6 & \better{100.8\%} \\
  
      & IVC-Prune  & 50\% & \better{\textbf{71.1}} & \uline{80.9} & \better{\textbf{70.6}} & \better{\textbf{61.9}}   & \better{\uline{78.1}} & \better{\uline{69.3}} & \better{\textbf{65.6}} & \better{\textbf{102.2\%}} \\
  
      & IVC-Prune+ & 10\% & \better{\uline{71.0}} & \textbf{81.0} & \better{\uline{70.4}} & \better{\uline{61.7}} & \better{\textbf{78.2}} & \better{\textbf{69.4}} & \better{\uline{65.4}} & \better{\uline{102.1\%}} \\

      \midrule
        \multirow{6}{*}{\makecell{\textbf{Qwen2.5-VL} \\ \textbf{7B}~\cite{bai2025qwen2}}} & \cellcolor{gray!15}Vanilla  & \cellcolor{gray!15}100\% & \cellcolor{gray!15}63.1 &  \cellcolor{gray!15}74.0 & \cellcolor{gray!15}62.9  & \cellcolor{gray!15}52.6  & \cellcolor{gray!15}65.1 & \cellcolor{gray!15}67.7 & \cellcolor{gray!15}60.4 & \cellcolor{gray!15} 100.0\%  \\
  
      & FastV~\cite{chen2024image} & 54\% & 62.7 & \better{\uline{74.1}} & 62.7 & 51.3 &  65.0 & \uline{67.7} & \uline{60.4} & 99.5\%  \\
  
      & PDrop~\cite{Xing_2025_CVPR} & 61\% & \uline{63.1} & 74.0 & 62.9 & \uline{52.6} & 64.0 & \uline{67.7} & \uline{60.4} & 99.8\% \\
      & VScan~\cite{zhang2025vscan} & 50\% & 62.3 & 72.3 & 62.3 & 52.1 & 64.6 & 65.5 & 60.2 & 98.6\% \\
  
      & IVC-Prune  & 50\% & \better{\textbf{63.4}} & \better{\textbf{74.3}} & \better{\uline{63.1}} & \better{\textbf{52.7}}   & \better{\textbf{65.7}} & \uline{67.7} & \better{\textbf{60.7}} & \better{\textbf{100.4\%}} \\
  
      & IVC-Prune+ & 10\%  &  63.0 & 73.8 & \better{\textbf{63.3}} & 52.0 & \better{\uline{65.4}} & \better{\textbf{67.9}} & 60.2 & \uline{99.9\%} \\
  
      \midrule
  
        \multirow{6}{*}{\makecell{\textbf{InternVL 2.5} \\ \textbf{8B}~\cite{chen2024internvl25}}}  & \cellcolor{gray!15}Vanilla & \cellcolor{gray!15}100\% & \cellcolor{gray!15}63.6 & \cellcolor{gray!15}75.8 & \cellcolor{gray!15}62.8 & \cellcolor{gray!15}52.3 & \cellcolor{gray!15}68.6 & \cellcolor{gray!15}70.4 & \cellcolor{gray!15}57.5 & \cellcolor{gray!15} 100.0\% \\
  
      & FastV~\cite{chen2024image}  & 53\%  & 62.9 & 73.3 & 61.6 & \better{\uline{53.7}} & 65.7 & 69.2 & 54.3 & 97.8\% \\
  
      & PDrop~\cite{Xing_2025_CVPR}  & 56\% & 62.1  & 73.4 & 62.8 & 50.1 & 66.5 & 68.6 & 55.2 & 97.2\%  \\
      & VScan~\cite{zhang2025vscan} & 50\% & \better{\uline{64.0}} & 74.4 & \better{\textbf{63.8}} & \better{\textbf{53.8}} & \uline{68.0} & \uline{70.0}  & 56.9 & \better{\uline{100.1\%}} \\
  
      & IVC-Prune & 50\%  & \better{\textbf{64.3}}  & \better{\textbf{76.4}} & \better{\uline{63.2}} & \better{53.1} & \textbf{68.3} & \textbf{70.1} & \better{\textbf{57.7}} & \better{\textbf{100.5\%}} \\
  
      & IVC-Prune+ & 10\%  &  \better{63.7} & \uline{74.8} & \better{\textbf{63.8}} & \better{52.7} & 67.8 & \textbf{70.1} & \uline{57.4} & 99.9\% \\

      \bottomrule
    \end{tabular}
  \end{table*}
\begin{table*}[t]
    \centering
    \small
\caption{Inference efficiency of Qwen3-VL-8B on RefCOCO and LVBench on a single H800 GPU. ``KV Cache'', ``Prefill Time'', and ``Decode Latency'' denote per-sample costs. Parentheses show relative improvements over the Vanilla model.}

    \label{tab:time_analysis}
    \begin{tabular}{cl|crrrr}
      \toprule
  
           \multirow{2}{*}{\textbf{Benchmark}} & \multirow{2}{*}{\textbf{Method}} &Average  &  KV Cache & Prefill Time & Decode Latency & Accuracy\\
  
           &  & Tokens (\%) $\downarrow$ &  (MB) $\downarrow$ & (ms)$\downarrow$ & (ms/token) $\downarrow$ & (\%)$\uparrow$ \\
  
      \midrule
  
        \multirow{5}{*}{\makecell{\textbf{RefCOCO} \\ \textbf{testA} }}  & \cellcolor{gray!15}Vanilla & \cellcolor{gray!15}100\% & \cellcolor{gray!15}48 {\scriptsize ($1.00\times$)} & \cellcolor{gray!15}190 {\scriptsize ($1.00\times$)} &  \cellcolor{gray!15}29.3 {\scriptsize ($1.00\times$)} & \cellcolor{gray!15}93.3 \\
  
      & FastV  & 53\% &  31 {\scriptsize ($1.55\times$)} &  156 {\scriptsize ($1.22\times$)} &  27.6 {\scriptsize ($1.06\times$)} &83.4 \\
      &  PDrop	 & 50\%	 &  29 {\scriptsize ($1.66\times$)}	 &  171 {\scriptsize ($1.11\times$)}  &  28.2 {\scriptsize ($1.04\times$)} &79.0  \\
      &  VScan	 & 50\%	 & 29 {\scriptsize ($1.66\times$)}	 & 166 {\scriptsize ($1.15\times$)}  & 27.7 {\scriptsize ($1.06\times$)} &88.3  \\
      & IVC-Prune   & 50\% &  29 {\scriptsize ($1.66\times$)} &   162 {\scriptsize ($1.17\times$)} &  27.4 {\scriptsize ($1.07\times$)} &93.1 \\

      \midrule
        \multirow{6}{*}{\makecell{\textbf{LVBench} }}  & \cellcolor{gray!15}Vanilla & \cellcolor{gray!15}100\% & \cellcolor{gray!15}4429 {\scriptsize ($1.00\times$)} & \cellcolor{gray!15}5434 {\scriptsize ($1.00\times$)} &  \cellcolor{gray!15}34.3 {\scriptsize ($1.00\times$)} & \cellcolor{gray!15}64.2 \\
  
      & FastV  & 53\% & 2391 {\scriptsize ($1.85\times$)} & 4345 {\scriptsize ($1.25\times$)}	 & 31.6 {\scriptsize ($1.09\times$)} & 61.8 \\
      &  PDrop	 & 50\%	 & 2270 {\scriptsize ($1.95\times$)}	 & 4564 {\scriptsize ($1.19\times$)}  & 32.3 {\scriptsize ($1.06\times$)} & 63.4 \\
      &  VScan	 & 50\%	 & 2270 {\scriptsize ($1.95\times$)}	 & 5112 {\scriptsize ($1.06\times$)}  & 31.8 {\scriptsize ($1.08\times$)} & 63.6 \\
      & IVC-Prune   & 50\% & 2268 {\scriptsize ($1.95\times$)} &  5064 {\scriptsize ($1.07\times$)} &  30.3 {\scriptsize ($1.13\times$)} & 65.6 \\
  
      & IVC-Prune+   & 10\% & 538 {\scriptsize ($8.23\times$)} &  	4903 {\scriptsize ($1.11\times$)} &  28.5 {\scriptsize ($1.20\times$)} & 65.4 \\

      \bottomrule
    \end{tabular}
  \end{table*}

\begin{table*}[t]
  \centering
  \setlength{\tabcolsep}{5pt}
  \caption{
  Ablation study comparing IVC tokens with alternative visual token patterns on Qwen2.5-VL-7B. Only the highlighted tokens, \colorbox{pinktoken}{pink tokens} (pattern-specific) and \colorbox{bluetoken}{blue tokens} (foreground), are retained as inputs. ``Random'' selects 15\% tokens at random. ``C Points'' are the corners plus the image center. $\text{IVC}^{X\%}$ denotes the actual retained-token ratio, so it is directly comparable to other patterns; $\text{IVC}^{10\%}, \text{IVC}^{15\%}, \text{IVC}^{30\%}$ correspond to $k_c=5\%, 10\%, 20\%$.}

    \label{tab:abl_ivc}
  \begin{tabular}{l|c@{\hspace{4.8pt}}c@{\hspace{4.8pt}}c@{\hspace{4.8pt}}c@{\hspace{4.8pt}}c@{\hspace{4.8pt}}c@{\hspace{4.8pt}}c@{\hspace{4.8pt}}c@{\hspace{4.8pt}}c@{\hspace{4.8pt}}c@{\hspace{4.8pt}}}
    \toprule

        \multirow{2}{*}{{\textbf{Pattern}}}
& None & Random$^{15\%}$  & C Points$^{3\%}$ & Window$^{13\%}$ & Diagonal$^{18\%}$ & IVC$^{10\%}$  & IVC$^{15\%}$ & IVC$^{30\%}$ & Vanilla \\
    \cmidrule(lr){2-10}
    & \includegraphics[width=1.2cm, height=1.2cm]{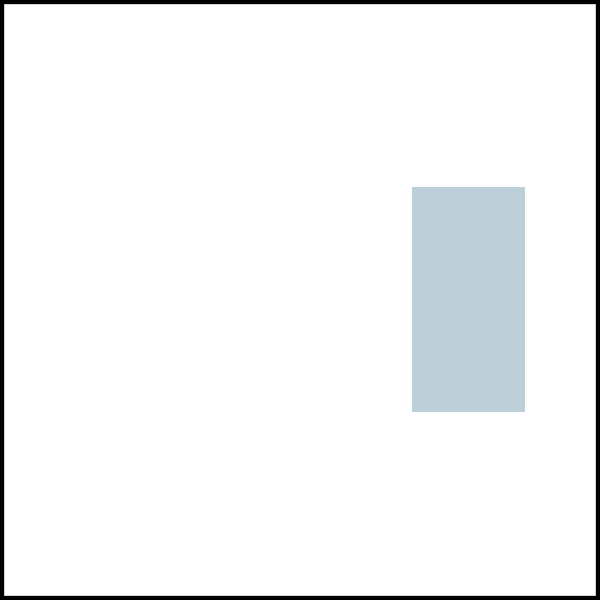} 
    & \includegraphics[width=1.2cm, height=1.2cm]{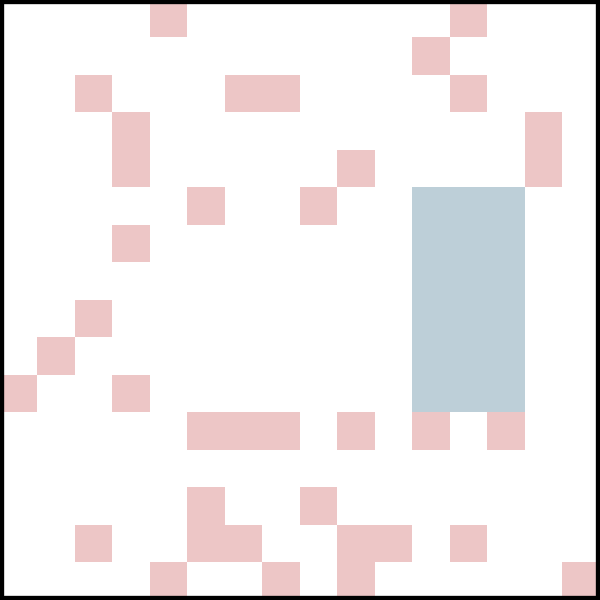} 
    & \includegraphics[width=1.2cm, height=1.2cm]{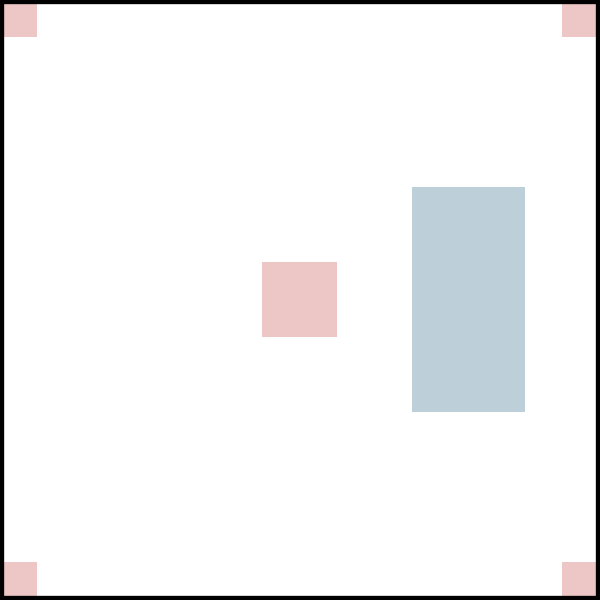} 
    & \includegraphics[width=1.2cm, height=1.2cm]{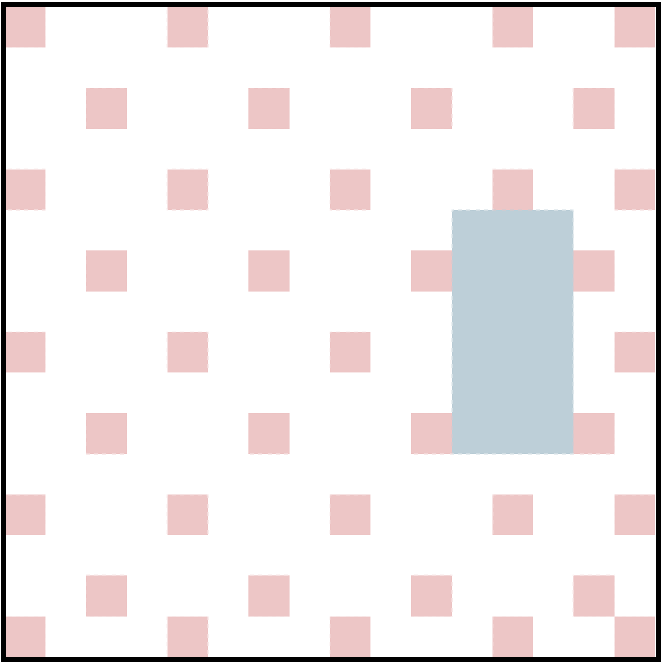} 

    & \includegraphics[width=1.2cm, height=1.2cm]{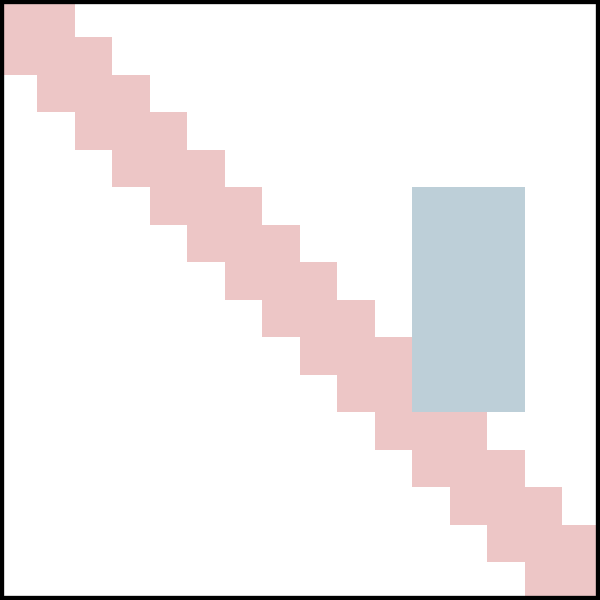} 

    & \includegraphics[width=1.2cm, height=1.2cm]{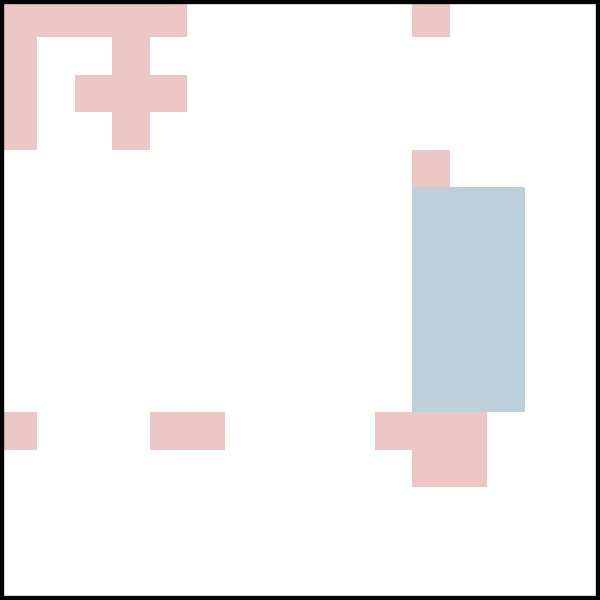} 
    & \includegraphics[width=1.2cm, height=1.2cm]{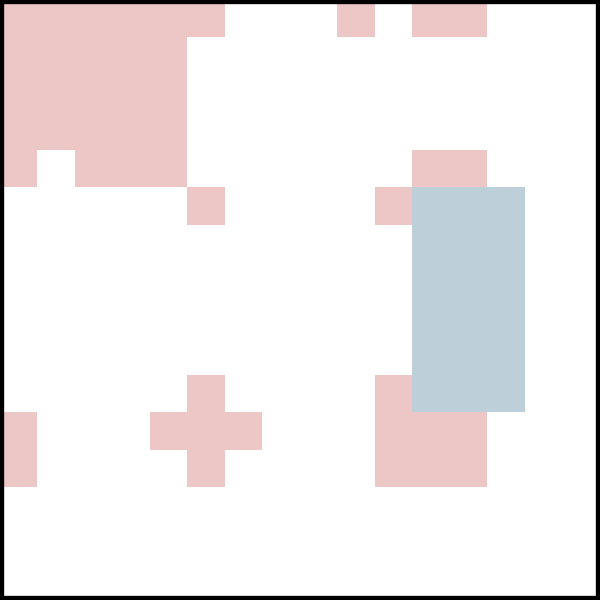} 
    & \includegraphics[width=1.2cm, height=1.2cm]{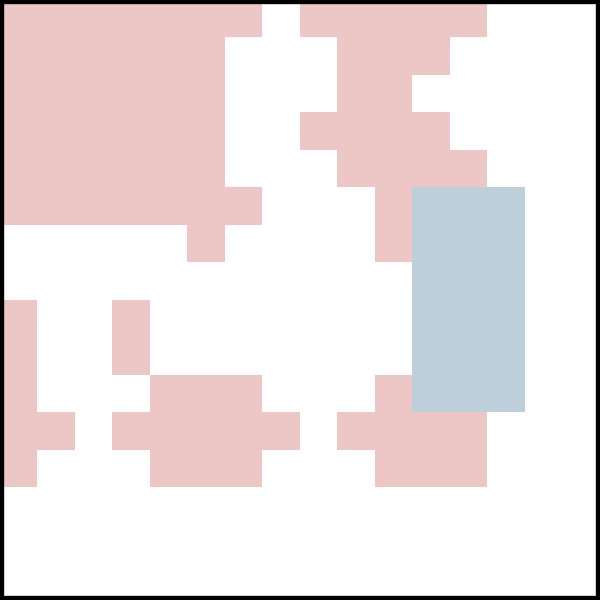} 
    & \includegraphics[width=1.2cm, height=1.2cm]{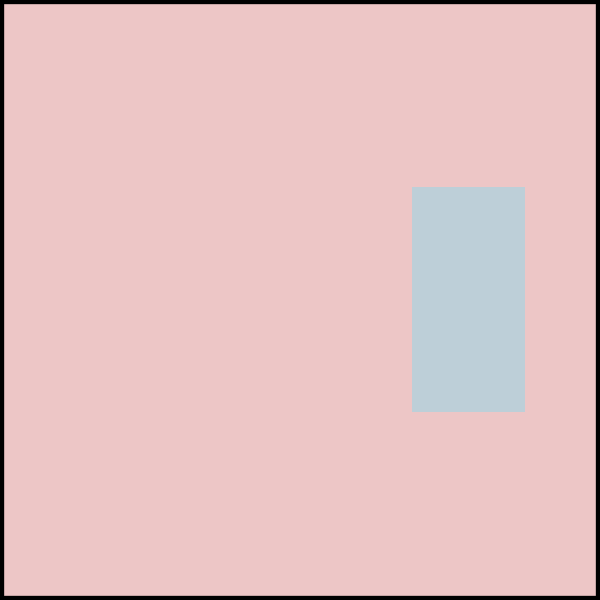} \\
    \midrule
    RefCOCO\textsubscript{testA}    & 58.0 & 79.3  & 73.5 &  89.0 & 89.8 & 89.1 & 92.8  & \textbf{93.3} & 92.2 \\
    RefCOCO+\textsubscript{testA}   & 56.8 & 77.6 &  71.8 &  86.3 & 87.0 & 87.0 & 90.0 & \textbf{90.4} & 88.0 \\
  GQA\textsubscript{choose all}  & 90.3 & 92.0  & 91.3  & 92.3 & 92.3  & 93.3 & 93.3 & \textbf{93.7} & \textbf{93.7}\\
    \bottomrule
  \end{tabular}
\end{table*}
\subsection{Efficiency Analysis}
Tab.~\ref{tab:time_analysis} compares different token pruning methods on Qwen3-VL-8B, with all measurements taken on a single H800 GPU. We evaluate on two benchmarks with contrasting sequence lengths: RefCOCO\textsubscript{testA}~\cite{refcoco}, a single-image grounding benchmark, and LVBench~\cite{wu2024longvideobench}, a long-video understanding benchmark whose hour-long inputs yield a much longer token sequence. On RefCOCO\textsubscript{testA}, FastV~\cite{chen2024image}, PDrop~\cite{Xing_2025_CVPR}, VScan~\cite{zhang2025vscan}, and IVC-Prune all retain about half of the visual tokens and reduce KV-cache size by a comparable margin. Only IVC-Prune preserves grounding accuracy (93.1 vs. 93.3 for Vanilla). Compared with the other methods, our IVC-Prune has comparable KV Cache size and prefill time, while requiring less decode latency. On LVBench, IVC-Prune+ keeps only 10\% of the visual tokens while still achieving 65.4 vs. 64.2 for Vanilla. Our prefill time is shorter than Vanilla (4903~ms vs. 5434~ms). IVC-Prune+ lowers both KV-cache and decoding latency relative to Vanilla (538~MB and 28.5~ms/token vs. 4429~MB and 34.3~ms/token), while being more efficient than the other methods in terms of KV Cache size and decode latency. This confirms that our method achieves the best accuracy--efficiency trade-off across both image and video understanding tasks.

\begin{table}[t]
  \centering
  \small
  \setlength{\tabcolsep}{3.0pt}
  \caption{Ablation study on the impact of IVC tokens, using the Qwen2.5-VL-7B model. ``w/ '' indicates that extra IVC tokens are added to the visual input. ``w/o'' indicates removing IVC tokens from the visual input.}
  \label{tab:other_ivc}
  \resizebox{\linewidth}{!}{%
  \begin{tabular}{l l | c c c c}
  \toprule
    \textbf{Method} & \textbf{Config.}
      & \makecell{\textbf{RefCOCO}\\testA}
      & \makecell{\textbf{RefCOCO+}\\testA}
      & \makecell{\textbf{MMB}\\EN} & \textbf{SEED} \\
    \midrule
    \multirow{2}{*}{Vanilla} & \cellcolor{gray!15}Default & \cellcolor{gray!15}92.2 & \cellcolor{gray!15}88.0 & \cellcolor{gray!15}82.4 & \cellcolor{gray!15}76.7 \\
    & w/o IVC & 84.1  & 79.4 & 82.2 & 76.1\\
    \midrule
     \multirow{2}{*}{IVC-Prune}   & Default & 92.0 & 87.4 & 82.6 & 76.7 \\
                             & w/o IVC   & 76.0 & 71.3 & 80.6 & 75.2 \\
    \midrule
    \multirow{2}{*}{FastV}  & Default & 74.4  & 68.9 & 80.5 & 72.9 \\
                             & w/ IVC  & 82.1  & 76.5 & 80.5 & 74.6 \\
    \midrule
    \multirow{2}{*}{PDrop}     & Default  & 77.6  & 72.1 & 78.9 & 74.0 \\
  & w/ IVC  & 83.9  & 76.5 & 79.2 & 74.6 \\
    \bottomrule
  \end{tabular}%
  }
\end{table}

\subsection{Ablation Studies}

\medskip
\noindent
\textbf{Impact of IVC Tokens.}\; Tab.~\ref{tab:other_ivc} isolates the contribution of IVC tokens on Qwen2.5-VL-7B. For each method, the total token budget is kept identical across configurations, with IVC tokens either removed from or added to the visual input. Removing IVC tokens causes substantial performance drops on visual grounding tasks on RefCOCO\textsubscript{testA}~\cite{refcoco}: Vanilla degrades from 92.2 to 84.1 (-8.1), and IVC-Prune from 92.0 to 76.0 (-16.0). Conversely, adding IVC tokens to other pruning methods yields significant improvements: FastV~\cite{chen2024image} increases from 74.4 to 82.1 (+7.7) and PDrop~\cite{Xing_2025_CVPR} from 77.6 to 83.9 (+6.3). These results confirm that IVC tokens are essential for spatial reasoning and can be seamlessly integrated into existing pruning methods to enhance their spatial reasoning capabilities. Although IVC tokens primarily target spatial reasoning, they still bring consistent gains on non-/weakly-spatial tasks such as SEEDBench~\cite{li2023seed} and MMBench~\cite{liu2024mmbench}.

\begin{table*}[t]
  \centering
  \caption{Ablation on foreground token selection on Qwen2.5-VL-7B, \textbf{with IVC tokens} included in all settings. Stage 1 denotes Semantic Seed Identification. Stage 2 denotes Contextual Foreground Refinement. The variant “Stage 1+2 w/ Text–Image Attention” replaces the value‑similarity scoring in Stage 1+2 with conventional text–image attention scores.}
\label{tab:abl_foreground}
\begin{tabular}{l c | cccc}
\toprule
\textbf{Method} & \textbf{Avg. Tokens} & \textbf{RefCOCO\textsubscript{testA}} &  \textbf{RefCOCO+\textsubscript{testA}} & \textbf{MMB\textsubscript{EN}} &  \textbf{SEED}\\
\midrule
\cellcolor{gray!15}Vanilla (No Pruning) & \cellcolor{gray!15}100\% & \cellcolor{gray!15}92.2 & \cellcolor{gray!15}88.0 & \cellcolor{gray!15}82.4 & \cellcolor{gray!15}76.7 \\

Stage 1 & 50\% & 92.0 & 87.1 & 82.7 & 76.6 \\

Stage 1 + Stage 2 (Ours)
& 50\% & 92.0 & 87.4 & 82.6 & 76.7 \\

Stage 1+2 w/ Text–Image Attention & 50\% & 90.9 & 85.7 & 82.2 & 76.6 \\

\bottomrule
\end{tabular}
\end{table*}

\begin{table}[t]
  \centering
  \small
  \setlength{\tabcolsep}{3.0pt}
  \caption{Ablation study on applying our method to Qwen2.5-VL models with different model sizes (3B, 7B, and 32B).  }
  \label{tab:abl_para}
  \resizebox{\linewidth}{!}{%
  \begin{tabular}{@{}c l | c c c c}
    \toprule
    \textbf{Params.} & \textbf{Method}
      & \makecell{\textbf{RefCOCO}\\testA}
      & \makecell{\textbf{RefCOCO+}\\testA}
      & \makecell{\textbf{MMB}\\EN} & \textbf{SEED} \\
    \midrule
    \multirow{4}{*}{3B} & \cellcolor{gray!15}Vanilla & \cellcolor{gray!15}89.6 & \cellcolor{gray!15}82.5 & \cellcolor{gray!15}76.7 & \cellcolor{gray!15}73.8 \\
    & FastV  & 81.2 & 71.0 & 73.8 & 70.3  \\
     &  PDrop & 	67.6 & 56.8	 & 71.7 & 68.4 \\
    & IVC-Prune   & \textbf{89.1} & \textbf{81.7} & \textbf{75.9} & \textbf{73.5} \\
    \midrule
    \multirow{4}{*}{7B} & \cellcolor{gray!15}Vanilla & \cellcolor{gray!15}92.2 & \cellcolor{gray!15}88.0 & \cellcolor{gray!15}82.4 & \cellcolor{gray!15}76.7 \\
    & FastV  & 74.4  & 68.9 & 80.5 & 72.9 \\
    &  PDrop	 &  77.6 &  	72.1	 &  78.9 & 74.0	 \\
    & IVC-Prune   & \textbf{92.0} & \textbf{87.4} & \textbf{82.6} & \textbf{76.7} \\
    \midrule
    \multirow{4}{*}{32B} & \cellcolor{gray!15}Vanilla & \cellcolor{gray!15}91.3 & \cellcolor{gray!15}86.7 & \cellcolor{gray!15}86.8 & \cellcolor{gray!15}76.9 \\
    & FastV  & 74.3 & 67.1 & 81.3 & 70.8 \\
    & PDrop	 & 49.8	 & 43.6	 & 68.0 & 66.0	 \\
    & IVC-Prune   & \textbf{91.1} & \textbf{86.3} & \textbf{85.8}  & \textbf{76.7} \\
    \bottomrule
  \end{tabular}%
  }
\end{table}

\medskip
\noindent
\textbf{Effectiveness of IVC Tokens Compared to Alternative Patterns.}\; Tab.~\ref{tab:abl_ivc} isolates token-selection quality by restricting the comparison to benchmarks with foreground annotations: the grounding datasets and GQA\textsubscript{choose all} (GQA\textsubscript{CA})~\cite{zhang2025cross}. GQA\textsubscript{CA} is included deliberately, to show the IVC benefit is not limited to spatial reasoning. At a generous budget, $\text{IVC}^{30\%}$ already beats the full-token baseline on RefCOCO and RefCOCO+ (93.3 vs. 92.2, 90.4 vs. 88.0) and ties it on GQA (93.7 vs. 93.7). Shrinking the budget to $\text{IVC}^{15\%}$ (\textit{i.e.}, $k_c{=}10\%$; see Tab.~\ref{tab:abl_ivc}'s caption for the $\text{IVC}^{X\%}$-to-$k_c$ mapping) keeps most of this gain. We therefore adopt $k_c = 10\%$ as the default: it offers the best trade-off between accuracy and token cost.

\par
\medskip
\noindent
\textbf{Ablation of Foreground Token Selection.}\; Tab.~\ref{tab:abl_foreground} isolates the foreground-selection mechanism on Qwen2.5-VL-7B, keeping IVC tokens fixed across all settings. Semantic seed identification alone (stage 1) already recovers most of the performance, but still falls short of the full two-stage method, most visibly on RefCOCO+\textsubscript{testA} (87.1 vs. 87.4).  This gap is what the refinement stage closes. Swapping value-similarity scores for raw text-image attention scores costs more: -1.1 on RefCOCO\textsubscript{testA} and -1.7 on RefCOCO+\textsubscript{testA}, consistent with attention being distorted by positional bias. MMBench and SEEDBench barely move across settings, suggesting these benchmarks are not very sensitive to which foreground visual tokens are kept.

\par
\medskip
\noindent
\textbf{Effectiveness Across Model Scales.}\; Tab.~\ref{tab:abl_para} evaluates Qwen2.5-VL at three scales (3B, 7B, and 32B parameters). IVC-Prune preserves vanilla performance at every scale, which indicates that the method's effectiveness does not depend on model capacity.

\par
\medskip
\noindent
\textbf{Ablation on Token Allocation Strategy.}\; To determine the optimal balance between spatial structure and semantic content, we conducted an ablation study on the IVC token ratio $k_c$. Holding the total budget at 50\% on Qwen2.5-VL 7B, we vary $k_c$ across 5\%, 10\%, and 20\%, assigning whatever remains to foreground tokens. Tab.~\ref{tab:ablation_ivc} shows that $k_c=$\textbf{10\%} works best. At 5\%, spatial fidelity is insufficient and performance drops. At 20\%, too much of the budget is taken from the foreground tokens, which also hurts performance.

\begin{table}[t]
    \centering
  \setlength{\tabcolsep}{2.6pt}
    \caption{Ablation study on token allocation strategy on Qwen2.5-VL-7B under a 50\% total token budget.}
    \label{tab:ablation_ivc}
    \begin{tabular}{l|cccc}
    \toprule
    \textbf{$k_c$} &  \textbf{RefCOCO\textsubscript{testA}} &  \textbf{RefCOCO+\textsubscript{testA}} & \textbf{SEED} & \textbf{MMB\textsubscript{EN}} \\

    \midrule
    5\% & 91.8 & 87.2 & 76.6 & 82.5 \\
    \textbf{10\% (Ours)} & \textbf{92.0} & \textbf{87.4} & \textbf{76.7} & \textbf{82.6} \\
    20\% & 91.3 & 87.0 & 76.6 & 82.3 \\
    \bottomrule
    \end{tabular}
\end{table}

\medskip
\noindent
\textbf{Ablation of Pruning Layer Selection.}\; As described in Sec.~\ref{sec:exp_details}, the pruning layer $l_s$ is selected based on performance on a small subset, fixed at $l_s=16$ for Qwen2.5-VL 7B. To verify that this choice is not overly sensitive, we sweep $l_s$ over a neighboring range (14--18) while keeping all other settings fixed, and report results in Tab.~\ref{tab:ablation_layer}. Performance stays nearly flat across this range, with RefCOCO\textsubscript{testA}, RefCOCO+\textsubscript{testA}, SEED, and MMB\textsubscript{EN} all varying by at most 0.2--0.5 points from our chosen $l_s=16$. This indicates that IVC-Prune is relatively robust to the setting of $l_s$ within a reasonable neighborhood.

\begin{table}[t]
    \centering
\caption{Ablation on pruning layer selection on Qwen2.5-VL 7B under a fixed 50\% token budget.}
    \label{tab:ablation_layer}
    \begin{tabular}{l|cccc}
    \toprule
    \textbf{$l_s$} &  \textbf{RefCOCO\textsubscript{testA}} &  \textbf{RefCOCO+\textsubscript{testA}} & \textbf{SEED} & \textbf{MMB\textsubscript{EN}} \\

    \midrule
    14 & 91.8 & 87.1 & 76.6 & 82.2 \\
    15 &  91.9 & 86.9 & 76.6 & 82.4 \\
    \textbf{16 (Ours)} & \textbf{92.0} & \textbf{87.4} & \textbf{76.7} & \textbf{82.6} \\
    17 & \textbf{92.0} & \textbf{87.4} & \textbf{76.7} & 82.5 \\
    18 & 91.8 & 87.3 & \textbf{76.7} & 82.5 \\

    \bottomrule
    \end{tabular}
\end{table}

\par
\medskip
\noindent
\textbf{Ablation of IVC-Prune+.}\; We analyze the intra-frame foreground allocation strategy of IVC-Prune+ (Sec.~\ref{sec:video_extension}), which distributes the foreground budget across frames in proportion to their semantic seed count. We compare against \emph{Global Top-$k$} (ranks all tokens jointly, ignoring frame identity), \emph{Uniform (all frames)} (splits the budget equally across all frames), and \emph{Uniform (active frames)} (splits it equally, but only among frames containing at least one seed), alongside frame-by-frame IVC-Prune as a reference. All variants are evaluated on Qwen3-VL-8B under a matched 10\% token budget on MVBench and LVBench. As shown in Tab.~\ref{tab:ablation_video_alloc}, IVC-Prune+ performs best, reaching 69.4 on MVBench and 65.4 on LVBench, even surpassing the unpruned Vanilla model (69.0 and 64.2). Allocation strategies that ignore frame relevance perform worst: \emph{Global Top-$k$} reaches only 68.8 and 64.5, and \emph{Uniform (all frames)} reaches 68.9 and 64.9, since they let a few salient frames dominate or waste budget on irrelevant ones. \emph{Uniform (active frames)} narrows this gap (69.2 and 65.3) but still lags behind IVC-Prune+, as it treats all active frames as equally important regardless of seed count. These results confirm that frame-aware allocation yields more balanced, query-relevant token coverage across the video.

\begin{table}[t]
    \centering
    \small
    \setlength{\tabcolsep}{3pt}
    \caption{Ablation study on the intra-frame token allocation strategy of IVC-Prune+, evaluated on Qwen3-VL-8B. ``Uniform (all frames)'' distributes the foreground budget equally across all frames; ``Uniform (active frames)'' distributes it equally only across frames with at least one semantic seed; ``Global Top-$k$'' ranks all tokens jointly without respecting frame identity.}
    \label{tab:ablation_video_alloc}
    \begin{tabular}{lc|cc}
    \toprule
    \textbf{Method} & \textbf{Avg. Tokens} & \textbf{MVBench} & \textbf{LVBench} \\
    \midrule
    \cellcolor{gray!15}Vanilla & \cellcolor{gray!15}100\% & \cellcolor{gray!15}69.0 & \cellcolor{gray!15}64.2 \\
    IVC-Prune & 10\% & 69.0 & 64.9 \\
    Global Top-$k$ & 10\% & 68.8  &  64.5 \\
    Uniform (all frames) & 10\% & 68.9 & 64.9 \\
    Uniform (active frames) & 10\% & 69.2 & 65.3 \\
    \textbf{IVC-Prune+} & 10\% & \textbf{69.4} & \textbf{65.4} \\
    \bottomrule
    \end{tabular}
\end{table}

\section{Discussion and Limitations}
\label{sec:discussion}
\subsection{Discussion on Novelty and Relation to Prior Work}
While token pruning is an established field, IVC-Prune introduces distinct theoretical and methodological innovations compared to prior token pruning approaches:

\medskip
\noindent
\textbf{Theoretical analysis for spatial reasoning in LVLMs.} To the best of our knowledge, we give the first theoretical account of how RoPE's mathematical structure in LVLMs supports spatial reasoning. It shows that specific token positions act as Implicit Visual Coordinate (IVC) tokens, carrying the absolute spatial information required for object localization at any image resolution. This analysis offers novel mechanistic insights into how LVLMs localize objects at arbitrary resolutions, a fundamental property previously unexplored.

\medskip
\noindent
\textbf{Explanation of early-layer pruning sensitivity.}
Prior work~\cite{Xing_2025_CVPR, ye2025atp} reports steep performance drops from pruning early transformer layers, but left the cause unexplained. Our controlled ablations (Tab.~\ref{tab:detailed_only_foreground}, Tab.~\ref{tab:abl_ivc}) show that the sensitivity stems from the loss of IVC tokens, not from early-layer pruning itself. Building on this, we design a single-selection strategy that prunes early-layer KV caches while preserving performance. This achieves better cache reduction and faster decoding in cases where prior training-free methods avoid early layers altogether to protect quality.

\medskip
\noindent
\textbf{Cross-Architecture Robustness.}
We design a two-stage foreground selection method: value-vector similarity first proposes semantic seeds, which are then expanded through contextual refinement. Because value vectors carry no positional embedding, this sidesteps the positional bias that raw attention scores would otherwise introduce. The method transfers across image inputs with no per-architecture tuning, giving competitive results on five LVLMs and twenty benchmarks.

\medskip
\noindent
\textbf{Absolute position embedding as an implicit scale reference.}
Beyond the RoPE-based IVC mechanism, we identify another mechanism: the ViT's absolute position embedding (abs-PE) causally determines the \emph{scale} at which localization is reported (Sec.~\ref{sec:abspe_scale}), via a break-and-repair intervention. This position-scale decomposition is, to our knowledge, the first causal account of how LVLMs jointly resolve \emph{where} an object is and \emph{how large} the image is. It also explains why token pruning methods that retain IVC tokens while leaving the visual encoder unchanged do not affect the scale of reported coordinates.

\medskip
\noindent
\textbf{Unified pruning for images and video via 3D coordinate decoupling.}
IVC-Prune+ (Sec.~\ref{sec:video_extension}) generalizes the IVC and foreground selection mechanisms from spatial (H, W) axes to a temporal-spatial (T, H, W) decoupling, treating image pruning as a degenerate case with a single frame. This unifies image and video token pruning under one mechanism-driven strategy rather than requiring a separate, ad hoc method for video.

\begin{table*}[t]
  \centering
  \small
  \caption{Analysis of the effect of clustering in SparseVLM. Top: visual grounding benchmarks; bottom: VQA benchmarks.}

  \begin{tabular}{lr|cccccccc|r}
    \toprule
 \multirow{2}{*}{\textbf{Method}} & \multirow{2}{*}{\textbf{A. T.}} & 
    \multicolumn{3}{c}{\textbf{RefCOCO}} & 
    \multicolumn{3}{c}{\textbf{RefCOCO+}} & 
    \multicolumn{2}{c}{\textbf{RefCOCOg}}  & \multicolumn{1}{|c}{\multirow{2}{*}{\textbf{Rel. Avg.}}}
\\
     & & testA & testB  & val  & testA & testB & val  & test & val & \\
    \midrule
    
     \cellcolor{gray!15}Vanilla & \cellcolor{gray!15}100\% & \cellcolor{gray!15}92.2 & \cellcolor{gray!15}84.7 & \cellcolor{gray!15}89.6 & \cellcolor{gray!15}88.0 & \cellcolor{gray!15}74.3 & \cellcolor{gray!15}82.8 & \cellcolor{gray!15}86.9 & \cellcolor{gray!15}86.8  & \cellcolor{gray!15}100\% \\
    
    IVC-Prune &  50\% &  92.0 &  84.5 &  89.3 &  87.4 &  74.1 &  82.4 &  86.5 &  86.5 & 99.6\% \\

     SparseVLM w/o clustering	 & 49\%	 & 77.2 & 	61.2 & 	69.1 & 	71.7 & 	53.5	 & 63.2	 & 63.2	 & 63.6	 &  76.1\% \\
   SparseVLM w clustering	 &  51\% & 14.1 & 	13.8 & 	14.2 & 	12.6 & 	11.7 & 	12.5	 & 12.3	 & 13.6 &	15.3\% \\
  
    \midrule
    \textbf{Method} & \textbf{A. T.} & \textbf{SEED} & \textbf{MMB\textsubscript{EN}}  & \textbf{MMS}  & \textbf{RWQA} & \textbf{MME} & \textbf{POPE} & \textbf{HallB} & \textbf{AI2D} &\textbf{Rel. Avg.} \\
  \midrule
     \cellcolor{gray!15}Vanilla & \cellcolor{gray!15}100\% & \cellcolor{gray!15}76.7 & \cellcolor{gray!15}82.4 & \cellcolor{gray!15}64.2 & \cellcolor{gray!15}67.8 & \cellcolor{gray!15}2310.6 & \cellcolor{gray!15}86.9 & \cellcolor{gray!15}51.5 & \cellcolor{gray!15}83.8 &  \cellcolor{gray!15}100.0\%\\

    IVC-Prune &  50\% &  76.7 & 82.6 &  62.9 &  68.2 &  2303.1 &  87.6 &  54.8 & 84.2 & 100.8\%  \\

   SparseVLM w/o clustering	 & 49\%	 & 74.9 & 	79.6 & 	45.6 & 61.4 & 2279.6	 & 85.9	 & 53.5	 & 82.3 & 94.4\% \\
   SparseVLM w clustering	 &  51\% & 74.8 & 	82.0 & 	61.3 & 67.8 & 2320.0 & 	86.8	 & 54.5 & 82.5 & 99.6\% \\

    \bottomrule
  \end{tabular}
  \label{tab:cluster}
\end{table*}

\subsection{Analysis of Clustering based Token Reduction Methods}
\label{sec:cluster_analysis} 
This section examines why clustering- or merging-based token reduction (\eg, Llava-PruMerge~\cite{shang2024llava}, SparseVLM~\cite{zhang2024sparsevlm,zhang2026sparsevlm+}, and PACT~\cite{dhouib2025pact}) struggles with spatial reasoning. Token pruning methods handle position IDs in one of two ways. They either keep the original IDs of the retained tokens, or they renumber position IDs to produce a contiguous index sequence. Keeping the original IDs preserves spatial consistency directly. Clustering or merging, as SparseVLM does, instead produces aggregated tokens whose IDs must be reconstructed after the fact. Those reconstructed indices no longer map to exact coordinates in the original visual grid. Therefore,  spatial location fidelity is lost.

We test this directly by reproducing SparseVLM on Qwen2.5-VL-7B under two settings: its default pipeline, clustering and merging included, and a variant with clustering switched off. Tab.~\ref{tab:cluster} shows the default pipeline collapses on RefCOCO spatial grounding, retaining just \textbf{15.3\%} of baseline accuracy. Turning clustering off recovers most of that gap, back up to \textbf{76.1\%}. The difference is therefore the merging step and its downstream position-ID reconstruction, not token removal itself. Interestingly, performance on general VQA tasks remains comparable to the Vanilla model when clustering is used, indicating that semantic information is largely preserved while spatial structure is compromised. These findings are consistent with prior work~\cite{chien2025grounding, huang2026ppe} and lead to an important conclusion: preserving the original position IDs is essential for tasks involving fine-grained spatial reasoning.

\subsection{Analysis of OCR Benchmarks.}
We evaluate the proposed IVC-Prune on three OCR benchmarks, DocVQA~\cite{Mathew_2021_WACV}, InfoVQA~\cite{Mathew_2022_WACV}, and OCRBench~\cite{liu2024ocrbench}, on Qwen3-VL-8B and Qwen2.5‑VL-7B (see Tab.~\ref{tab:ocr}). On DocVQA and InfoVQA, IVC‑Prune matches Vanilla accuracy on both architectures and consistently outperforms FastV and PDrop, indicating that it is well suited to high-resolution document VQA. On OCRBench, however, all pruning methods degrade substantially.
\begin{table}[t]
    \centering
    \small
    \setlength{\tabcolsep}{2pt}
    \caption{Evaluation results on OCR benchmarks.}
  \label{tab:ocr}
  \begin{tabular}{@{}c l c | ccc}
  \toprule
  \textbf{Model} & \textbf{Method} & \textbf{A. T.} & \textbf{DocVQA} & \textbf{ InfoVQA} & \textbf{OCRBench} \\
  \midrule
  \multirow{5}{*}{\makecell{\textbf{Qwen3-VL} \\ \textbf{8B}}}  & \cellcolor{gray!15}Vanilla & \cellcolor{gray!15}100\% & \cellcolor{gray!15}95.8 & \cellcolor{gray!15}83.4 & \cellcolor{gray!15}91.0 \\

  & FastV & 53\% & 72.5 & 52.8 & 44.8  \\

  & PDrop & 50\% & 84.7 & 60.6 & 40.7 \\
  & VScan & 50\% & \uline{91.8} & \uline{71.1} & \uline{72.4} \\

  & IVC-Prune & 50\% & \textbf{95.5} & \textbf{83.1} & \textbf{76.9} \\

  \midrule

  \multirow{5}{*}{\makecell{\textbf{Qwen2.5-VL} \\ \textbf{7B}}}  & \cellcolor{gray!15}Vanilla & \cellcolor{gray!15}100\% & \cellcolor{gray!15}94.9 & \cellcolor{gray!15}81.7 & \cellcolor{gray!15}88.4 \\

  & FastV & 52\% & 93.9 & 76.4 & \textbf{67.3}  \\

  & PDrop & 52\% & 93.8 & 69.4 & 62.0 \\

  & VScan & 50\% & \uline{94.2} & \uline{77.4}  & 65.3 \\

  & IVC-Prune & 50\% & \textbf{94.4} & \textbf{80.9} & \uline{66.3} \\

  \bottomrule
  \end{tabular}
  \end{table}

\begin{figure*}[t]
\centering
\includegraphics[width=\linewidth]{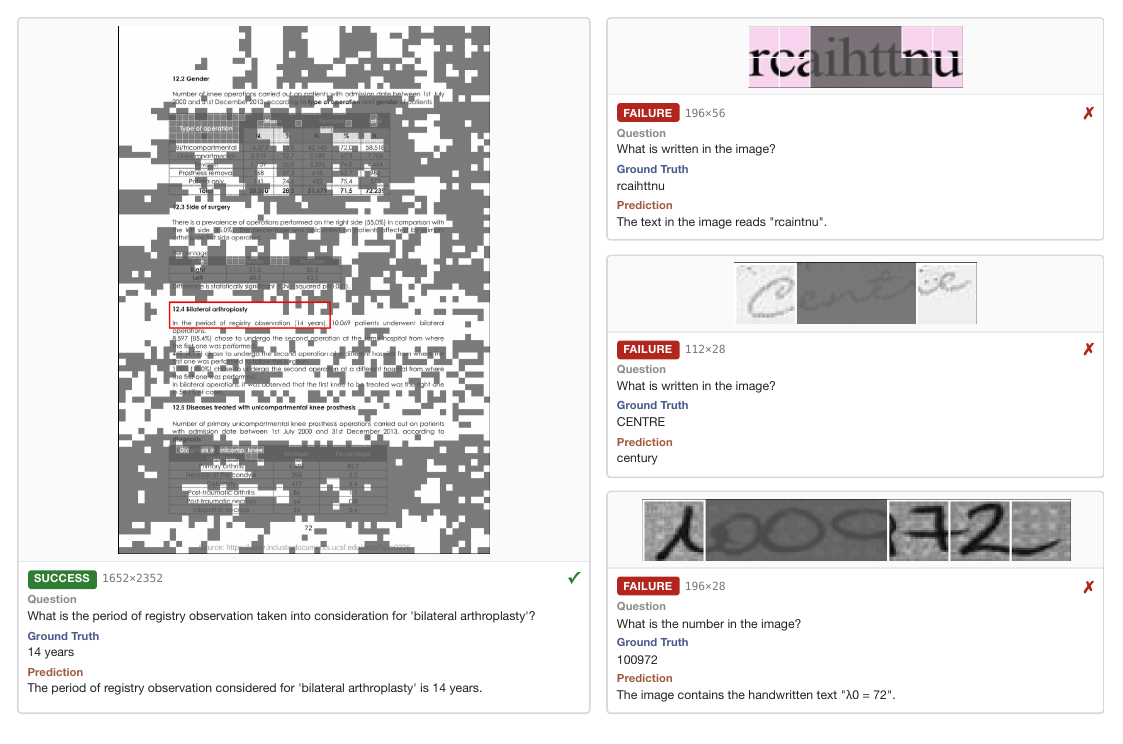}
\caption{Some illustrative examples of IVC-Prune on OCR benchmarks. Checkerboard overlays indicate the token pruning outcome at the pruning layer: white regions correspond to retained visual tokens, while black regions correspond to pruned tokens. For high-resolution document inputs, red bounding boxes are added post hoc to highlight the region relevant to the ground-truth answer.}
\label{fig:visualize}
\end{figure*}

To understand this gap, we break OCRBench down by task category on Qwen2.5-VL-7B (see Tab.~\ref{tab:ocrbench}). The most pronounced drops occur in \textbf{recognition-focused} tasks, specifically Text Recognition and Handwritten Recognition. Meanwhile, VQA categories remain largely unaffected. We attribute this gap to the nature of recognition-focused tasks: images typically contain densely packed characters or symbols with minimal background. Accurate recognition relies on preserving fine-grained visual details. Under a uniform 50\% pruning ratio, a substantial portion of tokens encoding these details are removed, leading to inevitable performance loss. Visualization examples in Fig.~\ref{fig:visualize} further support this analysis. Failure cases originate from recognition-focused tasks and relatively low-resolution images, which contain mostly foreground tokens relevant to text or symbolic content and thus leave little redundant information to prune. In contrast, the high-resolution document VQA case retains sufficient visual context even after pruning, sustaining strong performance despite the aggressive pruning ratio.

Overall, our findings highlight that the performance drop on OCRBench is not a general failure of the proposed IVC-Prune for high-resolution inputs, but rather a limitation in handling high-density text recognition. This suggests that \emph{adaptive} or \emph{task-aware} pruning strategies, which account for token density and semantic importance, may be necessary to maintain accuracy in such scenarios.
\begin{table}[t]
  \centering
  \small
  \setlength{\tabcolsep}{4pt}
  \renewcommand{\arraystretch}{1.15}
  \caption{Task-level breakdown of OCRBench performance on Qwen2.5-VL-7B. Values in
  parentheses are relative to Vanilla; the best pruning result in each row is in
  \textbf{bold}.}
  \label{tab:ocrbench}
  \resizebox{\columnwidth}{!}{%
  \begin{tabular}{@{}l r r r r@{}}
    \toprule
    \textbf{Task Category}
      & \multicolumn{1}{c}{\textbf{Vanilla}}
      & \multicolumn{1}{c}{\textbf{IVC-Prune}}
      & \multicolumn{1}{c}{\textbf{FastV}}
      & \multicolumn{1}{c}{\textbf{PDrop}} \\
      \midrule
    Scene Text VQA          & 17.9 & 17.6 \gp{98.3} & \textbf{17.7} \gp{98.9} & \textbf{17.7} \gp{98.9} \\
    Doc-oriented VQA        & 18.0 & \textbf{17.1} \gp{95.0} & 16.7 \gp{92.8} & 14.7 \gp{81.7} \\
    Key Extraction          & 18.2 & \textbf{16.8} \gp{92.3} & 13.0 \gp{71.4} & 11.8 \gp{64.8} \\
    Text Recognition        & 26.9 & 14.0 \gp{52.0} & \textbf{18.3} \gp{68.0} & 17.6 \gp{65.4} \\
    Handwritten Recog.      & 7.4  & 0.8 \gp{10.8} & \textbf{1.6} \gp{21.6} & 0.2 \gp{2.7} \\
    \midrule
    \textbf{Final Score}    & 88.4 & 66.3 \gp{75.0} & \textbf{67.3} \gp{76.1} & 62.0 \gp{70.1} \\
    \bottomrule
  \end{tabular}%
  }
\end{table}

\subsection{Limitations} 
While IVC‑Prune performs robustly across diverse LVLMs, some opportunities for refinement remain. First, our theoretical analysis assumes specific architectural properties. IVC token identification relies on the closed-form formulation of widely used RoPE. Likewise, the scale-reference property of abs-PE focuses on ViTs processing native image resolutions. Although we have extensively validated these properties via empirical analysis, formalizing them into universal theorems remains an open challenge. Second, our framework uses static pruning ratios. This setting ensures fair comparisons with prior methods. However, introducing dynamic mechanisms could further optimize performance by adapting to varying visual or temporal complexities. As shown in Fig.~\ref{fig:visualize}, this limitation is most visible on recognition-focused OCR inputs, where densely packed text leaves little redundant content. A fixed pruning ratio may remove tokens that carry important information in such cases. Finally, we currently select the pruning layer empirically using a benchmark subset. This practical approach yields reliable results. Developing automated layer-selection strategies is a promising future direction.

\section{Conclusion}

In this work, we show that object localization in LVLMs is governed by two spatial mechanisms. First, the mathematical structure of RoPE establishes an implicit visual coordinate system in closed form, encoding \emph{where} an object is located. Second, the ViT's absolute position embedding provides a crucial scale reference, causally verified via a break-and-repair intervention, fixing \emph{how large} the image is that the predicted coordinates refer to. Based on these findings, we propose IVC-Prune, a training-free strategy that preserves Implicit Visual Coordinate (IVC) tokens alongside semantically aligned foreground tokens. By decoupling the spatial and temporal axes of multimodal RoPE, we generalize this approach into IVC-Prune+, formulating image and video token pruning as a unified strategy. Extensive evaluations across five LVLM architectures and twenty benchmarks demonstrate that IVC-Prune discards roughly 50\% of visual tokens without compromising performance. For video applications, IVC-Prune+ achieves comparable accuracy to the vanilla model while retaining only 10\% of tokens. In the future, we plan to extend this theoretical analysis to broader architectures and move toward fully dynamic, automated pruning strategies. We hope our findings will inspire deeper investigations into positional encoding mechanisms and their fundamental role  in the spatial reasoning capabilities of LVLMs.



\bibliographystyle{IEEEtran}
\bibliography{IEEEfull}

@String(PAMI = {IEEE Trans. Pattern Anal. Mach. Intell.})

@String(CVPR= {IEEE Conf. Comput. Vis. Pattern Recog.})

@String(ICCV= {Int. Conf. Comput. Vis.})

@String(ECCV= {Eur. Conf. Comput. Vis.})

@String(NIPS= {Adv. Neural Inform. Process. Syst.})

@String(ACMMM= {ACM Int. Conf. Multimedia})

@String(ICLR = {Int. Conf. Learn. Represent.})

@String(AAAI = {Proc. AAAI Conf. Artif. Intell.})

@String(ICML = {Int. Conf. Mach. Learn.})

@article{su2024roformer,
  title={{RoFormer}: Enhanced transformer with rotary position embedding},
  author={Su, Jianlin and Ahmed, Murtadha and Lu, Yu and Pan, Shengfeng and Bo, Wen and Liu, Yunfeng},
  journal={Neurocomputing},
  volume={568},
  pages={127063},
  year={2024}
}

@inproceedings{refcoco,
  title={Modeling context in referring expressions},
  author={Yu, Licheng and Poirson, Patrick and Yang, Shan and Berg, Alexander C and Berg, Tamara L},
  booktitle=ECCV,
  pages={69--85},
  year={2016}
}

@inproceedings{zhang2025cross,
  title={Cross-modal information flow in multimodal large language models},
  author={Zhang, Zhi and Yadav, Srishti and Han, Fengze and Shutova, Ekaterina},
  booktitle=CVPR,
  pages={19781--19791},
  year={2025}
}

@article{2025gpt5,
  title={GPT-5 System Card},
  author={OpenAI},
  journal={openai.com/index/gpt-5-system-card},
  year={2025}
}

@inproceedings{refcocog,
  title={Generation and comprehension of unambiguous object descriptions},
  author={Mao, Junhua and Huang, Jonathan and Toshev, Alexander and Camburu, Oana and Yuille, Alan L and Murphy, Kevin},
  booktitle=CVPR,
  pages={11--20},
  year={2016}
}

@article{liu2023visual,
  title={Visual instruction tuning},
  author={Liu, Haotian and Li, Chunyuan and Wu, Qingyang and Lee, Yong Jae},
  journal=NIPS,
  volume={36},
  pages={34892--34916},
  year={2023}
}

@article{bai2025qwen2,
  title={{Qwen2.5-VL} technical report},
  author={Bai, Shuai and Chen, Keqin and Liu, Xuejing and Wang, Jialin and Ge, Wenbin and Song, Sibo and Dang, Kai and Wang, Peng and Wang, Shijie and Tang, Jun and others},
  journal={arXiv preprint arXiv:2502.13923},
  year={2025}
}

@article{wu2024deepseek,
  title={{DeepSeek-VL2}: Mixture-of-experts vision-language models for advanced multimodal understanding},
  author={Wu, Zhiyu and Chen, Xiaokang and Pan, Zizheng and Liu, Xingchao and Liu, Wen and Dai, Damai and Gao, Huazuo and Ma, Yiyang and Wu, Chengyue and Wang, Bingxuan and others},
  journal={arXiv preprint arXiv:2412.10302},
  year={2024}
}

@article{wang2025internvl3,
  title={{InternVL3.5}: Advancing Open-Source Multimodal Models in Versatility, Reasoning, and Efficiency},
  author={Wang, Weiyun and Gao, Zhangwei and Gu, Lixin and Pu, Hengjun and Cui, Long and Wei, Xingguang and Liu, Zhaoyang and Jing, Linglin and Ye, Shenglong and Shao, Jie and others},
  journal={arXiv preprint arXiv:2508.18265},
  year={2025}
}

@article{chen2024internvl25,
  title={Expanding performance boundaries of open-source multimodal models with model, data, and test-time scaling},
  author={Chen, Zhe and Wang, Weiyun and Cao, Yue and Liu, Yangzhou and Gao, Zhangwei and Cui, Erfei and Zhu, Jinguo and Ye, Shenglong and Tian, Hao and Liu, Zhaoyang and others},
  journal={arXiv preprint arXiv:2412.05271},
  year={2024}
}

@inproceedings{chen2025sepllm,
  title={{SepLLM}: Accelerate Large Language Models by Compressing One Segment into One Separator},
  author={Chen, Guoxuan and Shi, Han and Li, Jiawei and Gao, Yihang and Ren, Xiaozhe and Chen, Yimeng and Jiang, Xin and Li, Zhenguo and Liu, Weiyang and Huang, Chao},
  booktitle=ICML,
  year={2025}
}

@article{bai2024qwenvl,
title={Qwen-{VL}: A Versatile Vision-Language Model for Understanding, Localization, Text Reading, and Beyond},
author={Jinze Bai and Shuai Bai and Shusheng Yang and Shijie Wang and Sinan Tan and Peng Wang and Junyang Lin and Chang Zhou and Jingren Zhou},
year={2024},
journal={arXiv preprint arXiv:2308.12966}
}

@article{hu2024matryoshka,
  title={Matryoshka query transformer for large vision-language models},
  author={Hu, Wenbo and Dou, Zi-Yi and Li, Liunian and Kamath, Amita and Peng, Nanyun and Chang, Kai-Wei},
  journal=NIPS,
  volume={37},
  pages={50168--50188},
  year={2024}
}

@inproceedings{ye2025voco,
  title={{VoCo-LLaMA}: Towards vision compression with large language models},
  author={Ye, Xubing and Gan, Yukang and Huang, Xiaoke and Ge, Yixiao and Tang, Yansong},
  booktitle=CVPR,
  pages={29836--29846},
  year={2025}
}

@inproceedings{li2023blip,
  title={{BLIP}-2: Bootstrapping language-image pre-training with frozen image encoders and large language models},
  author={Li, Junnan and Li, Dongxu and Savarese, Silvio and Hoi, Steven},
  booktitle=ICML,
  pages={19730--19742},
  year={2023}
}

@inproceedings{sun2025lvpruning,
  title={{LVPruning}: An Effective yet Simple Language-Guided Vision Token Pruning Approach for Multi-modal Large Language Models},
  author={Sun, Yizheng and Xin, Yanze and Li, Hao and Sun, Jingyuan and Lin, Chenghua and Batista-Navarro, Riza Theresa},
  booktitle={Findings of the Association for Computational Linguistics: NAACL},
  pages={4299--4308},
  year={2025}
}

@inproceedings{
huang2025dynamicllava,
title={Dynamic-{LL}a{VA}: Efficient Multimodal Large Language Models via Dynamic Vision-language Context Sparsification},
author={Wenxuan Huang and Zijie Zhai and Yunhang Shen and Shaosheng Cao and Fei Zhao and Xiangfeng Xu and Zheyu Ye and Shaohui Lin},
booktitle=ICLR,
year={2025}
}

@inproceedings{li2024llama,
  title={{LlaMA-VID}: An image is worth 2 tokens in large language models},
  author={Li, Yanwei and Wang, Chengyao and Jia, Jiaya},
  booktitle=ECCV,
  pages={323--340},
  year={2024}
}

@inproceedings{chen2024image,
  title={An image is worth 1/2 tokens after layer 2: Plug-and-play inference acceleration for large vision-language models},
  author={Chen, Liang and Zhao, Haozhe and Liu, Tianyu and Bai, Shuai and Lin, Junyang and Zhou, Chang and Chang, Baobao},
  booktitle=ECCV,
  pages={19--35},
  year={2024}
}

@article{tong2025flowcut,
  title={{FlowCut}: Rethinking Redundancy via Information Flow for Efficient Vision-Language Models},
  author={Tong, Jintao and Jin, Wenwei and Qin, Pengda and Li, Anqi and Zou, Yixiong and Li, Yuhong and Li, Yuhua and Li, Ruixuan},
  journal=NIPS,
  volume={38},
  pages={94946--94973},
  year={2026}
}

@inproceedings{zhang2024sparsevlm,
  title={{SparseVLM}: Visual Token Sparsification for Efficient Vision-Language Model Inference},
  author={Zhang, Yuan and Fan, Chun-Kai and Ma, Junpeng and Zheng, Wenzhao and Huang, Tao and Cheng, Kuan and Gudovskiy, Denis and Okuno, Tomoyuki and Nakata, Yohei and Keutzer, Kurt and others},
  booktitle=ICML,
  year={2025}
}

@inproceedings{yang2025topv,
  title={{TopV}: Compatible token pruning with inference time optimization for fast and low-memory multimodal vision language model},
  author={Yang, Cheng and Sui, Yang and Xiao, Jinqi and Huang, Lingyi and Gong, Yu and Li, Chendi and Yan, Jinghua and Bai, Yu and Sadayappan, Ponnuswamy and Hu, Xia and others},
  booktitle=CVPR,
  pages={19803--19813},
  year={2025}
}

@InProceedings{Xing_2025_CVPR,
    author    = {Xing, Long and Huang, Qidong and Dong, Xiaoyi and Lu, Jiajie and Zhang, Pan and Zang, Yuhang and Cao, Yuhang and He, Conghui and Wang, Jiaqi and Wu, Feng and Lin, Dahua},
    title     = {Conical Visual Concentration for Efficient Large Vision-Language Models},
    booktitle = CVPR,
    year      = {2025},
    pages     = {14593-14603}
}

@inproceedings{shang2024llava,
  title={{LLaVA-PruMerge}: Adaptive token reduction for efficient large multimodal models},
  author={Shang, Yuzhang and Cai, Mu and Xu, Bingxin and Lee, Yong Jae and Yan, Yan},
  booktitle=ICCV,
  pages={22857--22867},
  year={2025}
}

@inproceedings{dhouib2025pact,
  title={{PACT}: Pruning and clustering-based token reduction for faster visual language models},
  author={Dhouib, Mohamed and Buscaldi, Davide and Vanier, Sonia and Shabou, Aymen},
  booktitle=CVPR,
  pages={14582--14592},
  year={2025}
}

@article{chien2025grounding,
  title={Grounding-Aware Token Pruning: Recovering from Drastic Performance Drops in Visual Grounding Caused by Pruning},
  author={Chien, Tzu-Chun and Lin, Chieh-Kai and Tsai, Shiang-Feng and Lai, Ruei-Chi and Chen, Hung-Jen and Sun, Min},
  journal={arXiv preprint arXiv:2506.21873},
  year={2025}
}

@article{zhang2024treat,
  title={Treat visual tokens as text? but your mllm only needs fewer efforts to see},
  author={Zhang, Zeliang and Pham, Phu and Zhao, Wentian and Wan, Kun and Li, Yu-Jhe and Zhou, Jianing and Miranda, Daniel and Kale, Ajinkya and Xu, Chenliang},
  journal={arXiv preprint arXiv:2410.06169},
  year={2024}
}

@article{zhang2024beyond,
  title={Beyond text-visual attention: Exploiting visual cues for effective token pruning in vlms},
  author={Zhang, Qizhe and Cheng, Aosong and Lu, Ming and Zhang, Renrui and Zhuo, Zhiyong and Cao, Jiajun and Guo, Shaobo and She, Qi and Zhang, Shanghang},
  journal=ICCV,
  year={2025}
}

@article{
    zhang2025vscan,
    title={{VS}can: Rethinking Visual Token Reduction for Efficient Large Vision-Language Models},
    author={Ce Zhang and Kaixin Ma and Tianqing Fang and Wenhao Yu and Hongming Zhang and Zhisong Zhang and Haitao Mi and Dong Yu},
journal={Transactions on Machine Learning Research},
issn={2835-8856},
year={2026},
}

@article{li2023seed,
  title={{SEEDBench}: Benchmarking multimodal llms with generative comprehension},
  author={Li, Bohao and Wang, Rui and Wang, Guangzhi and Ge, Yuying and Ge, Yixiao and Shan, Ying},
  journal={arXiv preprint arXiv:2307.16125},
  year={2023}
}

@inproceedings{liu2024mmbench,
  title={{MMBench}: Is your multi-modal model an all-around player?},
  author={Liu, Yuan and Duan, Haodong and Zhang, Yuanhan and Li, Bo and Zhang, Songyang and Zhao, Wangbo and Yuan, Yike and Wang, Jiaqi and He, Conghui and Liu, Ziwei and others},
  booktitle=ECCV,
  pages={216--233},
  year={2024}
}

@article{chen2024we,
  title={Are we on the right way for evaluating large vision-language models?},
  author={Chen, Lin and Li, Jinsong and Dong, Xiaoyi and Zhang, Pan and Zang, Yuhang and Chen, Zehui and Duan, Haodong and Wang, Jiaqi and Qiao, Yu and Lin, Dahua and others},
  journal=NIPS,
  volume={37},
  pages={27056--27087},
  year={2024}
}

@article{rwqa,
  title={Grok-1.5 vision preview: Connecting the digital and physical worlds with our first multimodal model.},
  author={X.AI Corp.},
  journal={https://x.ai/blog/grok-1.5v},
  year={2024}
}

@article{chaoyou2023mme,
  title={{MME}: A comprehensive evaluation benchmark for multimodal large language models},
  author={Chaoyou, Fu and Peixian, Chen and Yunhang, Shen and Yulei, Qin and Mengdan, Zhang and Xu, Lin and Jinrui, Yang and Xiawu, Zheng and Ke, Li and Xing, Sun and others},
  journal={arXiv preprint arXiv:2306.13394},
  year={2023}
}

@inproceedings{li2023evaluating,
  title={Evaluating Object Hallucination in Large Vision-Language Models},
  author={Li, Yifan and Du, Yifan and Zhou, Kun and Wang, Jinpeng and Zhao, Wayne Xin and Wen, Ji-Rong},
  booktitle={Proceedings of Conference on Empirical Methods in Natural Language Processing},
  pages={292--305},
  year={2023}
}

@inproceedings{guan2024hallusionbench,
  title={{HallusionBench}: an advanced diagnostic suite for entangled language hallucination and visual illusion in large vision-language models},
  author={Guan, Tianrui and Liu, Fuxiao and Wu, Xiyang and Xian, Ruiqi and Li, Zongxia and Liu, Xiaoyu and Wang, Xijun and Chen, Lichang and Huang, Furong and Yacoob, Yaser and others},
  booktitle=CVPR,
  pages={14375--14385},
  year={2024}
}

@inproceedings{singh2019towards,
  title={Towards vqa models that can read},
  author={Singh, Amanpreet and Natarajan, Vivek and Shah, Meet and Jiang, Yu and Chen, Xinlei and Batra, Dhruv and Parikh, Devi and Rohrbach, Marcus},
  booktitle=CVPR,
  pages={8317--8326},
  year={2019}
}

@inproceedings{kembhavi2016diagram,
  title={A diagram is worth a dozen images},
  author={Kembhavi, Aniruddha and Salvato, Mike and Kolve, Eric and Seo, Minjoon and Hajishirzi, Hannaneh and Farhadi, Ali},
  booktitle=ECCV,
  pages={235--251},
  year={2016}
}

@inproceedings{li2024mvbench,
  title={{MVBench}: A comprehensive multi-modal video understanding benchmark},
  author={Li, Kunchang and Wang, Yali and He, Yinan and Li, Yizhuo and Wang, Yi and Liu, Yi and Wang, Zun and Xu, Jilan and Chen, Guo and Luo, Ping and others},
  booktitle=CVPR,
  pages={22195--22206},
  year={2024}
}

@inproceedings{fu2025video,
  title={{Video-MME}: The first-ever comprehensive evaluation benchmark of multi-modal llms in video analysis},
  author={Fu, Chaoyou and Dai, Yuhan and Luo, Yongdong and Li, Lei and Ren, Shuhuai and Zhang, Renrui and Wang, Zihan and Zhou, Chenyu and Shen, Yunhang and Zhang, Mengdan and others},
  booktitle=CVPR,
  pages={24108--24118},
  year={2025}
}

@InProceedings{Zhou_2025_CVPR,
    author    = {Zhou, Junjie and Shu, Yan and Zhao, Bo and Wu, Boya and Liang, Zhengyang and Xiao, Shitao and Qin, Minghao and Yang, Xi and Xiong, Yongping and Zhang, Bo and Huang, Tiejun and Liu, Zheng},
    title     = {{MLVU}: Benchmarking Multi-task Long Video Understanding},
    booktitle = CVPR,
    year      = {2025},
    pages     = {13691-13701}
}

@inproceedings{duan2024vlmevalkit,
  title={{VLMEvalKit}: An open-source toolkit for evaluating large multi-modality models},
  author={Duan, Haodong and Yang, Junming and Qiao, Yuxuan and Fang, Xinyu and Chen, Lin and Liu, Yuan and Dong, Xiaoyi and Zang, Yuhang and Zhang, Pan and Wang, Jiaqi and others},
  booktitle=ACMMM,
  pages={11198--11201},
  year={2024}
}

@article{lu2022learn,
  title={Learn to explain: Multimodal reasoning via thought chains for science question answering},
  author={Lu, Pan and Mishra, Swaroop and Xia, Tanglin and Qiu, Liang and Chang, Kai-Wei and Zhu, Song-Chun and Tafjord, Oyvind and Clark, Peter and Kalyan, Ashwin},
  journal=NIPS,
  volume={35},
  pages={2507--2521},
  year={2022}
}

@inproceedings{shao2025growing,
  title={Growing a twig to accelerate large vision-language models},
  author={Shao, Zhenwei and Wang, Mingyang and Yu, Zhou and Pan, Wenwen and Yang, Yan and Wei, Tao and Zhang, Hongyuan and Mao, Ning and Chen, Wei and Yu, Jun},
  booktitle=ICCV,
  pages={1--xx},
  year={2025}
}

@inproceedings{arif2025hired,
  title={{HiRED}: Attention-Guided Token Dropping for Efficient Inference of High-Resolution Vision-Language Models},
  author={Arif, Kazi Hasan Ibn and Yoon, JinYi and Nikolopoulos, Dimitrios S and Vandierendonck, Hans and John, Deepu and Ji, Bo},
  booktitle=AAAI,
  volume={39},
  number={2},
  pages={1773--1781},
  year={2025}
}

@inproceedings{ye2025fit,
  title={Fit and prune: Fast and training-free visual token pruning for multi-modal large language models},
  author={Ye, Weihao and Wu, Qiong and Lin, Wenhao and Zhou, Yiyi},
  booktitle=AAAI,
  volume={39},
  number={21},
  pages={22128--22136},
  year={2025}
}

@article{jiang2024minference,
  title={{MInference} 1.0: Accelerating pre-filling for long-context llms via dynamic sparse attention},
  author={Jiang, Huiqiang and Li, Yucheng and Zhang, Chengruidong and Wu, Qianhui and Luo, Xufang and Ahn, Surin and Han, Zhenhua and Abdi, Amir H and Li, Dongsheng and Lin, Chin-Yew and others},
  journal=NIPS,
  volume={37},
  pages={52481--52515},
  year={2024}
}

@inproceedings{ye2025atp,
  title={{ATP-LLaVA}: Adaptive token pruning for large vision language models},
  author={Ye, Xubing and Gan, Yukang and Ge, Yixiao and Zhang, Xiao-Ping and Tang, Yansong},
  booktitle=CVPR,
  pages={24972--24982},
  year={2025}
}

@article{luan2025multi,
  title={Multi-Cue Adaptive Visual Token Pruning for Large Vision-Language Models},
  author={Luan, Bozhi and Zhou, Wengang and Feng, Hao and Wang, Zhe and Li, Xiaosong and Li, Houqiang},
  journal={arXiv preprint arXiv:2503.08019},
  year={2025}
}

@inproceedings{wen2025token,
    title ={Token Pruning in Multimodal Large Language Models: Are We Solving the Right Problem?},
   author={Zichen Wen and Yifeng Gao and Weijia Li and Conghui He and Linfeng Zhang},
    booktitle = {Findings of the Association for Computational Linguistics},
    year = {2025},
    pages = {15537--15549},
}

@article{liu2024ocrbench,
  title     = {{OCRBench}: On the hidden mystery of OCR in large multimodal models},
  author  = {Liu, Yuliang and Li, Zhang and Huang, Mingxin and Yang, Biao and others},
  journal  = {Science China Information Sciences},
  year         = {2024},
  volume       = {67},
  number  = {12},
  pages   =   {220102},
}

@InProceedings{Mathew_2022_WACV,
    author    = {Mathew, Minesh and Bagal, Viraj and Tito, Rub\`en and Karatzas, Dimosthenis and Valveny, Ernest and Jawahar, C.V.},
    title     = {{InfographicVQA} },
    booktitle = {Proceedings of the IEEE/CVF Winter Conference on Applications of Computer Vision},
    month     = {January},
    year      = {2022},
    pages     = {1697-1706}
}

@InProceedings{Mathew_2021_WACV,
    author    = {Mathew, Minesh and Karatzas, Dimosthenis and Jawahar, C.V.},
    title     = {{DocVQA}: A Dataset for VQA on Document Images},
    booktitle = {Proceedings of the IEEE/CVF Winter Conference on Applications of Computer Vision},
    month     = {January},
    year      = {2021},
    pages     = {2200-2209}
}

@inproceedings{khaki2025sparsevila,
  title={{SparseVILA}: Decoupling Visual Sparsity for Efficient VLM Inference},
  author={Khaki, Samir and Guo, Junxian and Tang, Jiaming and Yang, Shang and Chen, Yukang and Plataniotis, Konstantinos N and Lu, Yao and Han, Song and Liu, Zhijian},
  booktitle=ICCV,
  pages={23784--23794},
  year={2025}
}

@article{Qwen3-VL,
    title={{Qwen3-VL} Technical Report}, 
    author={Shuai Bai and Yuxuan Cai and Ruizhe Chen and Keqin Chen and Xionghui Chen and Zesen Cheng and Lianghao Deng and Wei Ding and Chang Gao and Chunjiang Ge and others},
    journal={arXiv preprint arXiv:2511.21631},
    year={2025}
}

@article{wu2024longvideobench,
  title={{LongVideoBench}: A benchmark for long-context interleaved video-language understanding},
  author={Wu, Haoning and Li, Dongxu and Chen, Bei and Li, Junnan},
  journal=NIPS,
  volume={37},
  pages={28828--28857},
  year={2024}
}

@inproceedings{huang2026ppe,
  title={{PPE}: Positional preservation embedding for token compression in multimodal large language models},
  author={Huang, Mouxiao and Jiang, Borui and Zheng, Dehua and Hu, Hailin and Han, Kai and Chen, Xinghao},
  booktitle=ICLR,
  volume={2026},
  pages={67656--67676},
  year={2026}
}

@article{Gemini,
  title={Gemini 3.1 Pro},
  author={Deepmind},
  journal={https://deepmind.google/models/gemini/pro/},
  year={2026}
}

@article{tschannen2025siglip,
  title={{SigLIP 2}: Multilingual vision-language encoders with improved semantic understanding, localization, and dense features},
  author={Tschannen, Michael and Gritsenko, Alexey and Wang, Xiao and Naeem, Muhammad Ferjad and Alabdulmohsin, Ibrahim and Parthasarathy, Nikhil and Evans, Talfan and Beyer, Lucas and Xia, Ye and Mustafa, Basil and others},
  journal={arXiv preprint arXiv:2502.14786},
  year={2025}
}

@inproceedings{
sun2026ivcprune,
title={{IVC-Prune}: Revealing the Implicit Visual Coordinates in {LVLM}s for Vision Token Pruning},
author={Zhichao Sun and Yidong Ma and Gang Liu and Nemo Chen and Xu Tang and Yao Hu and Yongchao Xu},
booktitle=ICLR,
year={2026},
}

@article{yang2026path,
  title={Path attention: Position encoding via accumulating householder transformations},
  author={Yang, Songlin and Shen, Yikang and Wen, Kaiyue and Tan, Shawn and Mishra, Mayank and Ren, Liliang and Panda, Rameswar and Kim, Yoon},
  journal=NIPS,
  volume={38},
  pages={62220--62247},
  year={2026}
}

@inproceedings{xiao2024efficient,
  title={Efficient streaming language models with attention sinks},
  author={Xiao, Guangxuan and Tian, Yuandong and Chen, Beidi and Han, Song and Lewis, Mike},
  booktitle=ICLR,
  volume={2024},
  pages={21875--21895},
  year={2024}
}

@article{yang2025qwen3,
  title={Qwen3 technical report},
  author={Yang, An and Li, Anfeng and Yang, Baosong and Zhang, Beichen and Hui, Binyuan and Zheng, Bo and Yu, Bowen and Gao, Chang and Huang, Chengen and Lv, Chenxu and others},
  journal={arXiv preprint arXiv:2505.09388},
  year={2025}
}

@article{xu2026deepseek,
  title={{DeepSeek-V4}: Towards highly efficient million-token context intelligence},
  author={Xu, Anyi and Lin, Bangcai and Xue, Bing and Wang, Bingxuan and Xu, Bingzheng and Wu, Bochao and Zhang, Bowei and Lin, Chaofan and Dong, Chen and Ling, Chenchen and others},
  journal={arXiv preprint arXiv:2606.19348},
  year={2026}
}

@article{zeng2026glm,
  title={{GLM-5}: from vibe coding to agentic engineering},
  author={Zeng, Aohan and Lv, Xin and Hou, Zhenyu and Du, Zhengxiao and Zheng, Qinkai and Chen, Bin and Yin, Da and Ge, Chendi and Huang, Chenghua and Xie, Chengxing and others},
  journal={arXiv preprint arXiv:2602.15763},
  year={2026}
}

@article{wang2024qwen2,
  title={{Qwen2-VL}: Enhancing vision-language model's perception of the world at any resolution},
  author={Wang, Peng and Bai, Shuai and Tan, Sinan and Wang, Shijie and Fan, Zhihao and Bai, Jinze and Chen, Keqin and Liu, Xuejing and Wang, Jialin and Ge, Wenbin and others},
  journal={arXiv preprint arXiv:2409.12191},
  year={2024}
}

@inproceedings{huang2026revisiting,
  title={Revisiting multimodal positional encoding in vision--language models},
  author={Huang, Jie and Liu, Xuejing and Song, Sibo and Hou, Ruibing and Chang, Hong and Lin, Junyang and Bai, Shuai},
  booktitle=ICLR,
  volume={2026},
  pages={124522--124539},
  year={2026}
}

@inproceedings{
dosovitskiy2021an,
title={An Image is Worth 16x16 Words: Transformers for Image Recognition at Scale},
author={Alexey Dosovitskiy and Lucas Beyer and Alexander Kolesnikov and Dirk Weissenborn and Xiaohua Zhai and Thomas Unterthiner and Mostafa Dehghani and others},
booktitle=ICLR,
year={2021},
}

@inproceedings{radford2021learning,
  title={Learning transferable visual models from natural language supervision},
  author={Radford, Alec and Kim, Jong Wook and Hallacy, Chris and Ramesh, Aditya and Goh, Gabriel and Agarwal, Sandhini and Sastry, Girish and Askell, Amanda and Mishkin, Pamela and Clark, Jack and others},
  booktitle=ICML,
  pages={8748--8763},
  year={2021},
  organization={PmLR}
}

@inproceedings{zhai2023sigmoid,
  title={Sigmoid loss for language image pre-training},
  author={Zhai, Xiaohua and Mustafa, Basil and Kolesnikov, Alexander and Beyer, Lucas},
  booktitle=ICCV,
  pages={11941--11952},
  year={2023}
}

@article{xu2024base,
  title={Base of rope bounds context length},
  author={Xu, Mingyu and Men, Xin and Wang, Bingning and Zhang, Qingyu and Lin, Hongyu and Han, Xianpei and others},
  journal=NIPS,
  volume={37},
  pages={87386--87410},
  year={2024}
}

@inproceedings{barbero2025round,
title={Round and Round We Go! What makes Rotary Positional Encodings useful?},
author={Federico Barbero and Alex Vitvitskyi and Christos Perivolaropoulos and Razvan Pascanu and Petar Veli{\v{c}}kovi{\'c}},
booktitle=ICLR,
year={2025},
}

@inproceedings{Jin2025massive,
  title ={Massive Values in Self-Attention Modules are the Key to Contextual Knowledge Understanding},
  author ={Jin, Mingyu and Mei, Kai and Xu, Wujiang and Sun, Mingjie and Tang, Ruixiang and Du, Mengnan and Liu, Zirui and Zhang, Yongfeng},
  booktitle =ICML,
  pages ={28063--28096},
  year ={2025},
  volume = {267}
}

@inproceedings{
oka2026frequency,
title={Frequency Bands in Ro{PE}: Base Frequency and Context Length Shape the Interpolation{\textendash}Extrapolation Trade-off},
author={Yui Oka and Itsumi Saito and Kyosuke Nishida and Kuniko Saito},
booktitle=ICLR,
year={2026},
}

@article{chen2026spider,
  title={{SPIDER}: Multi-Layer Semantic Token Pruning and Adaptive Sub-Layer Skipping in Multimodal Large Language Models},
  author={Chen, Tianxiang and Tan, Zhentao and Ye, Zi and Wu, Yue and Tu, Xiaobing and Ren, Jinkui and Zhang, Xiantao and Gong, Tao and Chu, Qi and Yu, Nenghai and others},
  journal=PAMI,
  year={2026}
}

@article{zhang2026sparsevlm+,
  title={{SparseVLM+}: Visual Token Sparsification With Improved Text-Visual Attention Pattern},
  author={Zhang, Yuan and Ma, Junpeng and Zhang, Qizhe and Fan, Chun-Kai and Zheng, Wenzhao and Cheng, Kuan and Lu, Jiwen and Zhang, Shanghang},
  journal=PAMI,
  year={2026}
}

@article{papa2024survey,
  title={A survey on efficient vision transformers: algorithms, techniques, and performance benchmarking},
  author={Papa, Lorenzo and Russo, Paolo and Amerini, Irene and Zhou, Luping},
  journal=PAMI,
  volume={46},
  number={12},
  pages={7682--7700},
  year={2024}
}

@article{rao2023dynamic,
  title={Dynamic spatial sparsification for efficient vision transformers and convolutional neural networks},
  author={Rao, Yongming and Liu, Zuyan and Zhao, Wenliang and Zhou, Jie and Lu, Jiwen},
  journal=PAMI,
  volume={45},
  number={9},
  pages={10883--10897},
  year={2023}
}

@article{zeng2024tcformer,
  title={TCFormer: Visual recognition via token clustering transformer},
  author={Zeng, Wang and Jin, Sheng and Xu, Lumin and Liu, Wentao and Qian, Chen and Ouyang, Wanli and Luo, Ping and Wang, Xiaogang},
  journal=PAMI,
  volume={46},
  number={12},
  pages={9521--9535},
  year={2024}
}

@article{cao2026madtp++,
  title={MADTP++: Bridge the Gap Between Token and Weight Pruning for Accelerating VLTs},
  author={Cao, Jianjian and Yu, Chong and Ye, Peng and Chen, Tao},
  journal=PAMI,
  year={2026}
}

\vfill

\end{document}